\documentclass[a4paper,12pt,oneside]{article}
\usepackage[left=25mm,right=25mm,top=26mm,bottom=29mm,footskip=14mm]{geometry}
\usepackage{amsmath,amssymb,amsthm,mathtools}
\usepackage{booktabs,array,graphicx}
\usepackage{microtype}
\usepackage[font=small,labelfont=bf,skip=6pt]{caption}
\usepackage{placeins}
\usepackage{titlesec}
\titleformat{\section}{\normalfont\Large\bfseries\raggedright}{\thesection.}{.6em}{}
\titleformat{\subsection}{\normalfont\large\bfseries\raggedright}{\thesubsection}{.65em}{}
\makeatletter
\renewcommand{\@maketitle}{%
  \begin{center}
    {\LARGE\@title\par}
    \vspace{1.15em}
    {\large\@author\par}
  \end{center}\par\vspace{.75em}}
\makeatother
\usepackage[round,authoryear]{natbib}
\usepackage[hidelinks,bookmarksnumbered,pdfdisplaydoctitle]{hyperref}
\allowdisplaybreaks[2]
\newenvironment{keywords}{\begin{quotation}\small\noindent\textbf{Keywords: }\ignorespaces}{\end{quotation}}
\newtheorem{theorem}{Theorem}
\newtheorem{lemma}[theorem]{Lemma}
\newtheorem{proposition}[theorem]{Proposition}
\newtheorem{corollary}[theorem]{Corollary}

\hypersetup{pdfauthor={Natsuki Kariya},pdfkeywords={singular learning theory, Bayesian learning, mixture models, stochastic thermodynamics, nonlinear response},pdftitle={Resolving Structure in Singular Bayesian Learning: Sample Insertion, Thermodynamic Geometry, and Higher-Order Response}}
\ifdefined\pdfinfoomitdate\pdfinfoomitdate=1\fi
\providecommand{\doiurl}[1]{\href{https://doi.org/#1}{doi: #1}.}
\newcommand{\E}{\mathbb E}\newcommand{\R}{\mathbb R}\newcommand{\V}{\operatorname{Var}}
\newcommand{\Cov}{\operatorname{Cov}}\newcommand{\KL}{\operatorname{KL}}\newcommand{\cum}{\operatorname{cum}}
\newcommand{\dd}{\,\mathrm d}\newcommand{\C}{\mathcal C}\newcommand{\I}{\mathcal I}
\newcommand{\ph}{\gamma}
\newcommand{\norm}[1]{\left\|#1\right\|}
\newtheorem{auxlemma}{Lemma}[section]

\title{Resolving Structure in Singular Bayesian Learning:\\[.15em]
  Sample Insertion, Thermodynamic Geometry,\\
  and Higher-Order Response}
\author{Natsuki Kariya\\[.3em]
  {\normalsize Mizuho Bank, Informatics and Mathematics Research Institute}\\
  {\normalsize 1--5--5 Otemachi, Chiyoda-ku, Tokyo 100-8176, Japan}\\[.15em]
  {\small\texttt{\href{mailto:natsuki.kariya@mizuho-rt.co.jp}{natsuki.kariya@mizuho-rt.co.jp}}}}

\date{}

\begin{document}
\maketitle
\begin{abstract}\noindent
Singular learning theory (SLT) describes Bayesian learning through the real log canonical threshold $\lambda$ and the singular fluctuation $\nu$.
Under realizability, they govern expected Bayes generalization error and WAIC penalties, respectively, but cannot fully distinguish posterior structures.
To track posterior changes, we raise one observation's likelihood weight from zero to one, linking SLT to Fisher geometry and stochastic thermodynamics.
For standard normal data, a Gaussian mixture and a product model share $\lambda$, $\nu$ and pole multiplicity, yet their fluctuation--dissipation ratios approach one from opposite sides.
In the mixture, a shared sign constraint and likelihood variation at fixed mean yield a positive correction of order $(\sqrt{n}\log n)^{-1}$.
The product model's correction is asymptotic to $-1/n$, as in regular Gaussian location models.
We find a negative $1/\log n$ volume term in both expected WAIC penalties and a positive prior-dependent contribution in the mixture.
When separation and prior width shrink as $n^{-1/4}$, the scaled expected response at fixed mean converges to $\Phi$, the effective degrees of freedom of the posterior mean $M(Z)$ of scaled excess variance.
Bayes generalization error $B_g$ satisfies $\lim_{n\to\infty}n\E B_g=\Phi+\tfrac12\E[(M(Z)-Z)^2]$.
For a mean-matched Gaussian null with known unit variance, the variance score $Z$ attains optimal local power.
\end{abstract}


\section{Introduction}\label{sec:intro}

Many models used in machine learning are singular.
In mixture models,
latent-variable models and neural networks, distinct parameter values
can represent the same distribution, and the Fisher information matrix
can become singular at such parameter values
\citep{watanabe2018,wei2023}. The likelihood-ratio statistic need not
have the usual asymptotic $\chi^2$ distribution \citep{fukumizu2003}.
In singular models, the asymptotics of the marginal likelihood depend
on the real log canonical threshold $\lambda$ and its multiplicity $m$
and cannot in general be inferred from the parameter dimension alone
\citep{watanabe2018}. Under realizability and the conditions of
Section~\ref{sec:ensemble}, the expected Bayes generalization error
behaves as $\lambda/n$, and the expected total variance penalty in the widely
applicable information criterion (WAIC) tends to $2\nu$, where $\nu$
is the singular fluctuation \citep{watanabe2010a,watanabe2010b}.
These quantities describe how fast learning proceeds, but they do not
tell us which of the structures nested in the model the data have begun
to distinguish.

In a mixture, for example, the data may determine the mean long before they
resolve the contribution of each component to the variance.
As the sample size grows, the competition between energy and entropy can shift
posterior mass between regions of parameter space, producing Bayesian phase
transitions \citep{watanabe2018,chen2026}. A fixed reduction in the minimum
Kullback--Leibler (KL) divergence $K$ eventually lowers the energy $nK$ enough
to outweigh a larger entropic penalty $\lambda_{\rm loc}\log n$, where
$\lambda_{\rm loc}$ is the local learning coefficient. We seek to measure how
the data redistribute posterior mass even when the scaled generalization error changes little.

Let $\pi_n$ denote the posterior distribution of the parameter $w$ after $n$ observations.
We insert a new observation $x$ by increasing its likelihood weight $\rho$ from zero to one.
The path $\pi_\rho\propto\pi_n p(x\mid w)^\rho$ has squared Fisher--Rao speed
$\I(\rho)=\V_{\pi_\rho}\log p(x\mid w)$ \citep{ito2018,itodechant2020},
even in a singular model. For an instantaneous switch at a fixed draw from $\pi_n$,
the mean dissipated work equals $\KL(\pi_0\|\pi_1)$ \citep{zwanzig1954,jarzynski1997},
a weighted integral of $\I$ (Proposition~\ref{prop:identities}).
This path gives the singular fluctuation $\nu$ of SLT a geometric interpretation.
For $\nu>0$, expected cumulative dissipation and action both grow as $\nu\log n$
(Proposition~\ref{prop:action} and Table~\ref{tab:dictionary}).

To identify the aspects of posterior structure left undetermined by the leading
laws of SLT, we compare the Gaussian mixture $(1-a)N(0,1)+aN(b,1)$ and the
product model $N(ab,1)$ under the same prior. For standard normal data, both
models are singular at the true parameter values $ab=0$ and share the same
triple of SLT invariants $(\lambda,m,\nu)=(1/2,2,1/2)$. Matching $m$ matters
because, under independent uniform priors, adding factors to a Gaussian mean
changes the $1/\log n$ correction to the expected WAIC penalty even at fixed
$\lambda$ and $\nu$ (Section~\ref{sec:log-corrections}).

\begin{figure}[!htbp]
\centering\includegraphics[width=.46\linewidth]{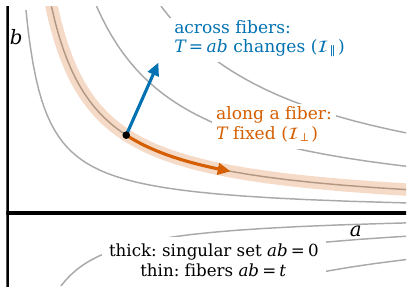}
\caption{Fibers of the mean $T=ab$ in the Gaussian mixture. The axes form the singular set $ab=0$. Each curve fixes a nonzero mean. The marginal and within-fiber scores are orthogonal in $L^2(\pi_\rho)$.}
\label{fig:schematic}
\end{figure}

Fixing the mean $T=ab$ reveals the difference (Figure~\ref{fig:schematic}).
On each interior fiber $T=t\ne0$ the product distribution is fixed, whereas
the mixture variance $1+tb-t^2$ varies with $b$. Conditioning on $T$ splits
the squared speed into the response of the marginal posterior of $T$ and the
response within fibers. The latter measures how an observation redistributes
posterior mass at fixed mean.

In this paper, we establish three consequences for learning and prediction.
First, fiber volume contributes a negative term of order $1/\log n$ to both
the scaled expected squared speed and the expected WAIC penalty in each model.
In the mixture, variation at fixed mean adds a positive prior-dependent term of the same order
(Theorem~\ref{thm:fisher} and Corollary~\ref{cor:action}). This term also
determines the leading loss from updating only the marginal posterior of $T$
(Corollary~\ref{cor:projection}).

Second, the expected third-order responses have opposite signs for large $n$.
In both, $a\ge0$ links the signs of $ab$ and $b$. In the mixture this constraint
combines with within-fiber variation to raise the fluctuation--dissipation ratio
above one (Theorem~\ref{thm:cubic}). As the prior half-width $B$ decreases, the marginal term
in the limiting cubic coefficient is of order $B$, whereas the within-fiber
and coupling terms are of order $B^3$. The resulting bias of the covariance
approximation to Gibbs leave-one-out loss is positive and of order $n^{-3/2}/\log n$
in the mixture and $-3/(2n^2)+o(n^{-2})$ in the product model.

Third, we study how the data begin to resolve excess variance as the components
merge. \citet{kariya2022} previously used a prior with shrinking support to analyze
the test of homogeneity for normal mixtures. We shrink both separation and prior
half-width as $n^{-1/4}$, placing excess variance on the $n^{-1/2}$ scale.
The scaled expected within-fiber response then converges to the effective degrees
of freedom $\Phi$ of the posterior mean $M(Z)$ of scaled excess variance.
Proposition~\ref{prop:local-separation} relates this sensitivity to the Bayes
generalization error $B_g$ via $\lim_{n\to\infty}n\E B_g=\Phi+\tfrac12\E[(M(Z)-Z)^2]$.
Here $Z$ is the limiting variance score, which yields an optimal local test against
a single Gaussian with the same mean and known unit variance (Corollary~\ref{cor:power}).

\emph{Related work.}
In overfitted mixtures, previous work relates priors to the behavior of redundant
components \citep{rousseau2011} and identifiability to estimation rates
\citep{ho2016,heinrich2018}. Other studies address model selection
\citep{watanabe2010a,drton2017}, variational free energy \citep{watanabe2006vb}
and posterior concentration \citep{alquier2020}. \citet{gu2018} established the local asymptotic
optimality of the variance score for the test of homogeneity in Gaussian
location mixtures with known variance.

The close connection between learning theory and statistical mechanics has
long informed the analysis of Bayesian free energy \citep{watanabe2018}.
We draw on the relation between thermodynamic length, Fisher geometry and dissipation
\citep{salamon1983,nulton1985,crooks2007}. Power posteriors support evidence
estimation \citep{friel2008}, and \citet{kuntz2025} relate Bayesian updating
to the Jarzynski equality. Along exponential paths the integrated variance
of the log density ratio equals the Jeffreys divergence \citep{brekelmans2020}.

Statistical work on observation weights offers a complementary perspective
on sample insertion. At unit observation weight, \citet{millar2007} derived the
local KL curvatures of the posterior, its marginals and the predictive law.
In observation-weight coordinates the Fisher metric
is the posterior covariance matrix $C$ of individual log likelihoods \citep{campbell2019}.
Global tempering probes $\mathbf1^\top C\mathbf1$, while the endpoint variances sum
to $\operatorname{tr}C$. Linear response underlies sensitivity analysis
\citep{giordano2018,elliott2026}, data attribution \citep{kreer2026,lee2026} and
predictive criteria \citep{watanabe2010a}. Third cumulants determine second derivatives
of posterior expectations \citep{iba2026}. In particular, \citet{ibayano2026} express
the error of the posterior covariance information criterion (PCIC) for Gibbs
leave-one-out loss through third cumulants at intermediate weights.

We extend SLT to sample insertion along this path, bringing information
geometry and statistical mechanics into a common analysis of Bayesian learning.
We differentiate the marginal and within-fiber responses along the entire path.
By applying this framework to a mixture and a product model with identical
$(\lambda,m,\nu)$, we derive asymptotic laws for higher-order responses and show
how they affect predictive criteria.

This paper is organized as follows. Section~\ref{sec:framework} develops the insertion identities
and the fiber decomposition. Section~\ref{sec:mixtures} establishes the response laws.
Section~\ref{sec:implications} applies them to approximate updates, WAIC and Gibbs leave-one-out loss.
Section~\ref{sec:numerics} tests the predictions in simulations and derives the local limit.
Section~\ref{sec:discussion} is devoted to discussion.


\section{Learning as a Sequence of Sample Insertions}\label{sec:framework}

We derive the posterior and predictive responses to a single observation, relate
them to leave-one-out loss and WAIC, and separate changes across and within fibers.

\subsection{Posterior and Predictive Responses to a Single Observation}\label{sec:dictionary}

Let $D_n=(X_1,\ldots,X_n)\sim q^n$ and draw $x\sim q$ independently.
Write $\E$ for joint expectation and $\E_x$ for expectation over $x$ alone.
At unit inverse temperature, the posterior under the prior $\varphi$ is
$\pi_n(\mathrm dw)\propto\varphi(w)\prod_{i=1}^n p(X_i\mid w)\dd w$.
Assume $p(x\mid w)>0$ almost everywhere under $q\otimes\pi_n$. Define
\begin{equation}\label{eq:path}
\begin{gathered}
f_x(w)\coloneqq\log\frac{q(x)}{p(x\mid w)},\qquad
\Psi(\rho)\coloneqq\log\mathbb E_{\pi_n}e^{-\rho f_x},\\
\pi_\rho(\mathrm dw)\coloneqq e^{-\rho f_x(w)-\Psi(\rho)}\,\pi_n(\mathrm dw),
\qquad 0\le\rho\le1.
\end{gathered}
\end{equation}
Geometrically, \eqref{eq:path} is the exponential geodesic from $\pi_0=\pi_n$ to the updated posterior $\pi_1$ \citep{amari2000}.
We assume finite normalizers and integrable bounds permitting differentiation under the integral and interchange of integrals. Then
\begin{equation}\label{eq:speed}
\partial_\rho\log\pi_\rho=-f_x+\mathbb E_{\pi_\rho}f_x,\qquad
\mathcal I(\rho)\coloneqq\Psi''(\rho)=\operatorname{Var}_{\pi_\rho}f_x,\qquad
\mathcal I'(\rho)=-\operatorname{cum}_{3,\pi_\rho}(f_x).
\end{equation}
Here $\I$ is the squared Fisher--Rao speed. In information geometry,
$\I'=\E_{\pi_\rho}[(\partial_\rho\log\pi_\rho)^3]$ is the Amari--Chentsov tensor
component $C_{\rho\rho\rho}$ in the natural coordinate $\rho$ \citep[Eq.~(103)]{nielsen2020}.
A protocol $\rho(t)$ has squared speed $\dot\rho(t)^2\I(\rho(t))$
\citep{ito2018,itodechant2020}. For $\rho(t)=t$ on $[0,1]$, the action
$\C_{n,x}\coloneqq\tfrac12\int_0^1\I(\rho)\dd\rho$ equals half the Jeffreys
divergence by \eqref{eq:action}.

For the predictive density $p_\rho(y)\coloneqq\E_{\pi_\rho}p(y\mid w)$,
\begin{equation}\label{eq:predictive-response}
\begin{aligned}
u_\rho(y)&\coloneqq\partial_\rho\log p_\rho(y)
=-\frac{\operatorname{Cov}_{\pi_\rho}(p(y\mid w),f_x)}{p_\rho(y)},\\
\mathcal I_{\rm pred}(\rho)&\coloneqq\int p_\rho(y)u_\rho(y)^2\,\mathrm dy\le\mathcal I(\rho).
\end{aligned}
\end{equation}
Under $\pi_\rho(\mathrm dw)p(y\mid w)\dd y$, $u_\rho$ is the conditional mean of the posterior score given $y$.
The gap is the expected conditional variance of the score. For $B_g(\rho)\coloneqq\KL(q\|p_\rho)$, $B_g'(\rho)=-\E_{y\sim q}u_\rho(y)$.

Relative to $\pi_n$, $\pi_\rho$ has energy $\rho f_x$. A sudden switch from zero to unit weight at
$w_0\sim\pi_0$ gives Zwanzig's identity, a special case of the Jarzynski equality \citep{zwanzig1954,jarzynski1997},
\begin{equation}\label{eq:jarzynski}
\mathcal W\coloneqq f_x(w_0),\qquad \Delta F\coloneqq-\Psi(1),\qquad
\mathbb E_{\pi_0}e^{-\mathcal W}=e^{-\Delta F}.
\end{equation}
Here $\mathcal W$ denotes work and $\Delta F$ the free energy difference.
Since $\log(\mathrm d\pi_0/\mathrm d\pi_1)=f_x-\Delta F$, the work variance and mean dissipated work are
\begin{equation}\label{eq:work}
V\coloneqq\operatorname{Var}_{\pi_0}f_x,\qquad
\Sigma\coloneqq\mathbb E_{\pi_0}\mathcal W-\Delta F=\mathrm{KL}(\pi_0\|\pi_1).
\end{equation}
Since $\Delta F=\log\{q(x)/p_0(x)\}$, the Bayes generalization error is $B_g\coloneqq B_g(0)=\E_x\Delta F$.
The Gibbs generalization error $G_g\coloneqq\E_{\pi_n}\KL(q\|p(\cdot\mid w))=\E_x\E_{\pi_0}\mathcal W$
therefore satisfies $G_g-B_g=\E_x\Sigma$ (Table~\ref{tab:dictionary}).

\begin{table}[!htbp]
\centering
\footnotesize
\renewcommand{\arraystretch}{1.1}
\setlength{\tabcolsep}{2pt}
\begin{tabular*}{\linewidth}{@{\extracolsep{\fill}}llll@{}}
\toprule
\shortstack[l]{Insertion path\\quantity} &
\shortstack[l]{SLT quantity\\or interpretation} &
\shortstack[l]{Thermodynamic\\interpretation} &
\shortstack[l]{Leading term\\in expectation}\\
\midrule
$-\Psi(1)$ & $\mathbb E_x\Delta F=B_g$ & Free energy change $\Delta F$
  & $\lambda/n$\\
$-\Psi'(0)$ & $\mathbb E_x\mathbb E_{\pi_0}\mathcal W=G_g$
  & Mean work $\mathbb E_{\pi_0}\mathcal W$ & $(\lambda+\nu)/n$\\
$\mathcal I(\rho)=\Psi''(\rho)$ & WAIC summand at $\rho=1$
  & Squared Fisher--Rao speed & $2\nu/n$\\
$\int_0^1(1-\rho)\mathcal I(\rho)\,\mathrm d\rho$ & $\mathbb E_x\Sigma=G_g-B_g$
  & Mean dissipation $\Sigma$ & $\nu/n$\\
$\tfrac12\int_0^1\mathcal I(\rho)\,\mathrm d\rho$ & $\tfrac12$ Jeffreys divergence
  & Action $\mathcal C_{n,x}$ & $\nu/n$\\
\addlinespace[2pt]
$\mathcal I'(\rho)=\Psi'''(\rho)$ & Third cumulant in & Rate of change of
  & $-3/n^2$ (location, product)\\
  & the integrand of~\eqref{eq:pcic} & squared speed
  & $\Theta(n^{-3/2}/\log n)$ (mixture)\\
\bottomrule
\end{tabular*}
\caption{Correspondence between sample insertion, SLT and stochastic thermodynamics.
The first five expectations have remainders $o(n^{-1})$ (Section~\ref{sec:ensemble}).
The last row covers Gaussian location, product and mixture models under standard normal data
(Section~\ref{sec:cubic}).}
\label{tab:dictionary}
\end{table}

\FloatBarrier
\subsection{The Fluctuation--Dissipation Relation and Leave-One-Out~Loss}\label{sec:identities}

Integrating $\partial_\rho\E_{\pi_\rho}f_x=-\I(\rho)$ gives the Gibbs leave-one-out (LOO)
loss shifted by $\log q(x)$, $G_{\mathrm{LOO}}\coloneqq\E_{\pi_0}f_x=\E_{\pi_1}f_x+\int_0^1\I(\rho)\dd\rho$.
The infinitesimal jackknife (IJ) uses the integrand at the right endpoint, giving
$G_{\mathrm{IJ}}\coloneqq\E_{\pi_1}f_x+\I(1)$ as in PCIC \citep{ibayano2026}.

\begin{proposition}[Insertion identities]\label{prop:identities}
If $\Psi''$ is absolutely continuous on $[0,1]$, then
\begin{align}
\Sigma&=\int_0^1(1-\rho)\,\mathcal I(\rho)\,\mathrm d\rho, &
2\Sigma-V&=\int_0^1(1-\rho)^2\,\mathcal I'(\rho)\,\mathrm d\rho,
\label{eq:kl-int}\\
\mathcal C_{n,x}&=\tfrac12\{\mathrm{KL}(\pi_0\|\pi_1)
+\mathrm{KL}(\pi_1\|\pi_0)\}, &
\mathcal C_{n,x}-\Sigma&=\tfrac12\int_0^1\rho(1-\rho)\,\mathcal I'(\rho)\,
\mathrm d\rho, \label{eq:action}
\end{align}
and the IJ error is
\begin{equation}\label{eq:pcic}
G_{\mathrm{IJ}}-G_{\mathrm{LOO}}
=\int_0^1\rho\,\mathcal I'(\rho)\,\mathrm d\rho
=-\int_0^1\rho\,\operatorname{cum}_{3,\pi_\rho}(f_x)\,\mathrm d\rho.
\end{equation}
\end{proposition}

\begin{proof}
Since $\Psi(0)=0$ and $\Psi'(\rho)=-\E_{\pi_\rho}f_x$, Taylor expansion at zero yields
the first identity in \eqref{eq:kl-int}. Expansion at one yields
$\KL(\pi_1\|\pi_0)=\int_0^1\rho\,\I(\rho)\dd\rho$, so the two divergences sum to $2\C_{n,x}$.
Integration by parts gives the remaining identities, with $G_{\mathrm{LOO}}$ in integral
form for \eqref{eq:pcic}.
\end{proof}

Equation~\eqref{eq:pcic} is the integral form of the IJ remainder in \citet{ibayano2026} for log loss.
If $\I'$ has a constant sign, the IJ error and the departure $2\Sigma-V$ from the
Gaussian work relation \citep{hummer2001} share that sign. We average before taking the ratio
\begin{equation}\label{eq:R1}
R_{\mathrm{FD}}\coloneqq\frac{2\mathbb E\Sigma}{\mathbb EV},\qquad
R_{\mathrm{FD}}-1=\frac{\int_0^1(1-\rho)^2\,\mathbb E\mathcal I'(\rho)\,\mathrm d\rho}
{\mathbb EV},\qquad 0<\mathbb EV<\infty.
\end{equation}
We assume $\int_0^1(1-\rho)^2\E|\I'(\rho)|\dd\rho<\infty$.
Appendix~\ref{app:nullresponse} considers the ratio conditional on $D_n$.

\subsection{Leading Asymptotics of Single and Sequential Updates}
\label{sec:ensemble}

Write $V_N^{\rm tr}\coloneqq\sum_i\V_{\pi_N} f_{X_i}$ for the training functional variance and define the normalized free energy
$F_N\coloneqq-\log\int\varphi(w)\prod_{i=1}^N\{p(X_i\mid w)/q(X_i)\}\dd w$.
For reinsertion of $X_i$, write $\I_{-i,i}$ for the squared speed.
Averaging $\I_{-i,i}(1)$ and $\I'_{-i,i}(1)$ over $i$ gives the WAIC penalty per observation
$V_N^{\rm tr}/N$ and the third functional cumulant, respectively \citep[Eqs.~(6), (21)]{watanabe2010a}.
At unit inverse temperature, the cubic term (coefficient $-1/6$) cancels between Bayes
cross-validation and WAIC \citep[Theorem~1 and Corollary~1]{watanabe2010a}. A cubic term remains in \eqref{eq:pcic}.

For $K(w)\coloneqq\KL(q\|p(\cdot\mid w))$, let $-\lambda$ be the rightmost pole of
$\zeta(s)\coloneqq\int K(w)^s\varphi(w)\dd w$ and $m$ its order.
At unit inverse temperature, $2\nu\coloneqq\lim_{N\to\infty}\E V_N^{\rm tr}$ when the limit exists.

\begin{proposition}[Leading asymptotics]\label{prop:leading}
Assume unit inverse temperature, realizability with $q$ in the KL support of the prior,
zero prior mass on $\{K=0\}$, a finite leading pole of $\zeta$ and conditions (1)--(4)
of \citet[Sec.~2.3]{watanabe2010a}. Then
\begin{equation}\label{eq:leading}
\sup_{0\le\rho\le1}\bigl|n\mathbb E\mathcal I(\rho)-2\nu\bigr|\to0,\qquad
\sup_{0\le\rho\le1}\mathbb E|\mathcal I'(\rho)|=O(n^{-3/2}).
\end{equation}
Consequently $n\mathbb E\Sigma\to\nu$. If $\nu>0$, then $R_{\mathrm{FD}}\to1$,
giving the leading fluctuation--dissipation relation in expectation \citep{hummer2001}.
\end{proposition}

\begin{proof}
Relative to $\pi_{n+1}$, the density of $\pi_\rho$ is proportional to $e^{\alpha f_x}$,
where $\alpha=1-\rho\in[0,1]$. The tilted moment bound of
\citet[p.~3577, Lemma~1(2), Eq.~(14)]{watanabe2010a} covers $|\alpha|\le2$ at unit inverse temperature.
Exchangeability transfers the bound on the sample average to the last observation,
so $\sup_\rho\E\E_{\pi_\rho}|f_x|^3=O(n^{-3/2})$. By Jensen's inequality, centering increases
this bound at most eightfold. Thus \eqref{eq:speed} bounds $\I'$, and integration yields
$\sup_\rho\E|\I(\rho)-\I(1)|=O(n^{-3/2})$.
Finally, $\E\I(1)=\E V_{n+1}^{\mathrm{tr}}/(n+1)$ and $\E V_{n+1}^{\mathrm{tr}}\to2\nu$
yield the first limit. Now apply \eqref{eq:kl-int}.
\end{proof}

Under the same conditions, $\mathbb EB_g=\lambda/n+o(n^{-1})$ and
$F_N=\lambda\log N-(m-1)\log\log N+O_{\mathbb P}(1)$
\citep{watanabe2010b,watanabe2018}. This proves the first five rows of Table~\ref{tab:dictionary}.
We prove Theorem~\ref{thm:fisher} directly since Section~\ref{sec:class} does not require $L^s(q)$ analyticity.

\begin{proposition}[Cumulative action]
\label{prop:action}
Assume \eqref{eq:leading} and fix $n_0$ with integrable initial summands.
Then $\C^{(N)}\coloneqq\sum_{n=n_0}^{N-1}\C_{n,X_{n+1}}$ satisfies
\begin{equation}\label{eq:cum-action}
\mathbb E\mathcal C^{(N)}
=\frac12\sum_{k=n_0+1}^{N}\frac{\mathbb EV_k^{\mathrm{tr}}}{k}+O(1)
=\nu\log N+o(\log N).
\end{equation}
\end{proposition}

\begin{proof}
For the $k$th insertion, write $\I_k=\I_{k-1,X_k}$.
By \eqref{eq:leading}, $\E|\I_k(\rho)-\I_k(1)|
\le\int_\rho^1\E|\I_k'(s)|\dd s=O(k^{-3/2})$ uniformly in $\rho$. Hence
\[
\E\bigl|\C_{k-1,X_k}-\tfrac12\I_k(1)\bigr|
\le\tfrac12\int_0^1\E|\I_k(\rho)-\I_k(1)|\dd\rho=O(k^{-3/2}).
\]
Since $\E\I_k(1)=\E V_k^{\mathrm{tr}}/k$ by exchangeability and $\sum_k k^{-3/2}<\infty$,
summation yields the first equality in \eqref{eq:cum-action}. The second follows from
$\E V_k^{\mathrm{tr}}\to2\nu$ and $\sum_{k\le N}1/k=\log N+O(1)$.
\end{proof}

By \eqref{eq:action} and \eqref{eq:leading},
$\E|\C-\Sigma|\le\sup_\rho\E|\I'(\rho)|/12=O(n^{-3/2})$,
so expected cumulative dissipation differs from expected action by $O(1)$.

\subsection{Marginal and Within-Fiber Responses}\label{sec:feature}

We extend the case-weight analysis of \citet{millar2007} to the entire path.
Let $T=T(w)$ be a measurable map between standard Borel spaces, so that regular conditional laws exist.
At fixed $(D_n,x)$, let $m_f,v_f,\kappa_f$ denote the first three conditional cumulants
of $f_x$ given $T$ under $\pi_\rho$. Since $\E_{\pi_\rho}[f_x-m_f\mid T]=0$, the marginal score
$-(m_f-\E_{\pi_\rho}f_x)$ and the within-fiber score $-(f_x-m_f)$ are orthogonal.
We differentiate the resulting Fisher information chain rule \citep{amari2000,itodechant2020}.

\begin{proposition}[Decomposition along a collective variable]\label{prop:feature}
If differentiation under the tilt is valid for marginal and conditional
moments through total order three, then
\begin{align}
\mathcal I&=\mathcal I_\parallel+\mathcal I_\perp, &
\mathcal I_\parallel&\coloneqq \operatorname{Var}(m_f),\quad
\mathcal I_\perp\coloneqq \mathbb E_{\pi_\rho}v_f, \label{eq:feat-split}\\
\mathcal I_\parallel'&=-\operatorname{cum}_3(m_f)
-2\operatorname{Cov}(m_f,v_f), \label{eq:feat-par}\\
\mathcal I_\perp'&=-\mathbb E_{\pi_\rho}\kappa_f-\operatorname{Cov}(m_f,v_f),
\label{eq:feat-perp}\\
\operatorname{cum}_3(f_x)&=\operatorname{cum}_3(m_f)
+\mathbb E_{\pi_\rho}\kappa_f+3\operatorname{Cov}(m_f,v_f).
\label{eq:feat-cum3}
\end{align}
Integrating \eqref{eq:feat-split} with weight $1/2$ gives
$\C=\C_\parallel+\C_\perp$.
\end{proposition}

\begin{proof}
Within each fiber, $\partial_\rho m_f=-v_f$ and $\partial_\rho v_f=-\kappa_f$.
Differentiating the outer expectation introduces the marginal score
$-(m_f-\E_{\pi_\rho}f_x)$. Applying these rules to \eqref{eq:feat-split} yields
\eqref{eq:feat-par} and \eqref{eq:feat-perp}. Their sum is $\I'$, so \eqref{eq:feat-cum3} follows from \eqref{eq:speed}.
\end{proof}

We condition on $y$ for the gap in \eqref{eq:predictive-response} and on $T$ for $\I_\perp$.
Neither dominates in general, since $T=w$ gives $\I_\perp=0$ and constant $T$ gives $\I_\perp=\I$.
The law of total cumulance
\eqref{eq:feat-cum3} \citep{brillinger1969} couples the two contributions through $\Cov(m_f,v_f)$.

A \emph{coarse-grained update} changes only the marginal law of $T$.
Write $\mathcal Q_T(\pi_n)$ for the laws $Q\ll\pi_n$ with $T$-measurable density ratio,
and use a superscript $T$ for a marginal.

\begin{proposition}[Coarse-grained updates]\label{prop:projection}
Assume $\mathrm{KL}(\pi_\rho\|\pi_n)<\infty$. Then
$\widehat\pi_{\rho,T}(\mathrm dw)\coloneqq \int\pi_n(\mathrm dw\mid T=t)\,\pi_\rho^T(\mathrm dt)$
minimizes $\mathrm{KL}(\pi_\rho\|Q)$ over $Q\in\mathcal Q_T(\pi_n)$.
The minimum $K_T(\rho)$ satisfies
\begin{equation}\label{eq:conditional-projection}
\begin{aligned}
K_T(\rho)&=
\mathbb E_{t\sim\pi_\rho^T}
\mathrm{KL}\{\pi_\rho(\cdot\mid T=t)\|\pi_n(\cdot\mid T=t)\}\\
&=\mathrm{KL}(\pi_\rho\|\pi_n)-\mathrm{KL}(\pi_\rho^T\|\pi_n^T).
\end{aligned}
\end{equation}
If
$|f_x|\le A$ $\pi_n$-almost surely, then for $0\le\rho\le1$, with
$m_f,v_f,\kappa_f$ evaluated under $\pi_n$,
\begin{equation}\label{eq:projection}
\begin{aligned}
K_T(\rho)&=\frac{\rho^2}2\mathcal I_\perp(0)
-\frac{\rho^3}6\bigl\{2\mathbb E_{\pi_n}\kappa_f
+3\operatorname{Cov}_{\pi_n}(m_f,v_f)\bigr\}+\varepsilon_T(\rho),\\
|\varepsilon_T(\rho)|&\le10\rho^4e^{6A}\,\mathbb E_{\pi_n}f_x^4.
\end{aligned}
\end{equation}
\end{proposition}

The KL chain rule identifies the minimizer (Appendix~\ref{app:projection}).
Matching the marginal cancels the purely marginal third cumulant in \eqref{eq:projection}
but requires both $\E_{\pi_n}[e^{-\rho f_x}\mid T]$ and the original marginal.
For the induced predictive density $\widehat p_{\rho,T}$, data processing gives
$\KL(p_\rho\|\widehat p_{\rho,T})\le K_T(\rho)$.


\section{Higher-Order Responses in Overfitted Mixtures}\label{sec:mixtures}

We separate the effects of fiber volume and likelihood variation on the squared speed,
then examine how a sign constraint affects the third cumulant of the path score.

\subsection{Mixtures and Product Models}\label{sec:class}

The mixture and product models share a prior on $[0,1]\times[-B,B]$ and the coordinate
$T=ab$. One mixture component has the true density $q$. Write
\begin{equation}\label{eq:class}
p_{a,b}(x)\coloneqq(1-a)q(x)+a\,q_b(x)=q(x)\{1+ab\,s_b(x)\},\qquad s_b\coloneqq(q_b/q-1)/b.
\end{equation}
The contrast $s_b$ extends continuously to the tangent score $s_0$ at zero.
Assume $\E_qs_b=0$ and $\E_qs_0^2=1$. The contrast varies with $x$, whereas the path
score in \eqref{eq:speed} varies with $w$ at fixed data. The product likelihood depends
only on $T$. For the prior, we restrict and normalize a nonnegative weight $\varphi$
defined on a larger fixed rectangle, with $\varphi(0,0)>0$.

\emph{(i) Bounded component contrasts.}
On a fixed interval $[-b_{\max},b_{\max}]$, assume $s_b(x)$ is $C^2$ in $b$, with
$s_b$ and its first two derivatives uniformly bounded in $(b,x)$ outside a common $q$-null set.
Take $\varphi\in C^2$ and $p_{\mathrm{prod}}(x\mid a,b)\coloneqq q(x)\{1+ab\,s_0(x)\}$.

\emph{(ii) Gaussian components.}
For $q=\ph$ standard normal and $q_b=\ph(\cdot-b)$, the contrast
$s_b(x)=(e^{bx-b^2/2}-1)/b$ is unbounded.
Take $\varphi\in C^4$ and $p_{\mathrm{prod}}(x\mid a,b)\coloneqq\ph(x-ab)$.

\emph{Amplitude and shape.}
Project $s_b$ onto $s_0$ in $L^2(q)$ to isolate the tangent amplitude. With
$c_b\coloneqq\E_q(s_bs_0)$ and $R_b\coloneqq s_b-c_bs_0$,
we have $\|s_b\|_2^2=c_b^2+\|R_b\|_2^2$ and
\begin{equation}\label{eq:score}
 \frac{p_{a,b}}{q}-1=T s_b=T_*s_0+T R_b,\qquad
 T_*\coloneqq\E_{p_{a,b}}s_0(X)=T c_b.
\end{equation}
At fixed $T_*$, only the shape term $T R_b$ can vary.
For Gaussian components, $s_0(x)=x$, $c_b=1$ and $\|R_b\|_2^2=(e^{b^2}-1)/b^2-1$,
so both coordinates equal the mixture mean.

\emph{Volume of a fiber.}
Both models share a logarithmic volume factor. For $z\coloneqq\sqrt n\,ab\ne0$ and
$r\coloneqq|b|$, $a\ge0$ implies $b=\operatorname{sgn}(z)r$ and $a=|z|/(\sqrt n\,r)$.
The area element $n^{-1/2}\dd z\dd r/r$ yields fiber volume
$\int_{|z|/\sqrt n}^B\dd r/r=\ell_n-\log|z|$, where $\ell_n\coloneqq\log(B\sqrt n)$.
For bounds on learning coefficients in general mixtures, see \citet{yamazaki2003}.

\subsection{Logarithmic Corrections and Multiplicity}\label{sec:log-corrections}
\label{sec:fisher}

The shape and amplitude corrections depend on the prior only through its relative
density $\omega(b)\coloneqq\varphi(0,b)/\varphi(0,0)$ along $a=0$. Define
\begin{equation}\label{eq:J}
 (J_{\mathrm{shape}},J_{\mathrm{amp}})
 \coloneqq\int_{-B}^{B}\bigl(\|R_b\|_2^2,(c_b-1)^2\bigr)
 \frac{\omega(b)}{c_b^3}\frac{\dd b}{|b|}.
\end{equation}
These integrals are finite since $R_b=O_{L^2}(b)$, $c_b-1=O(b)$ and $c_b$ stays
away from zero under the assumptions below. For Gaussian components, $J_{\mathrm{amp}}=0$
and, with $\bar\omega(r)\coloneqq\{\omega(r)+\omega(-r)\}/2$,
\begin{equation}\label{eq:Jw}
J_{\mathrm{shape}}=J_\omega(B)\coloneqq
2\int_0^B\bar\omega(r)\|R_r\|_2^2\frac{\dd r}{r},
\qquad J_1(B)=\frac{B^2}2+\frac{B^4}{12}+O(B^6).
\end{equation}
The subscript $1$ denotes a uniform prior. Varying $\omega$ can change \eqref{eq:J} at fixed $(\lambda,m,\nu)$.

\begin{theorem}[Squared Fisher--Rao speed in overfitted mixtures]\label{thm:fisher}
Let the data have density $q$ and put $\delta_B\coloneqq\sup_{|b|\le B}\|R_b\|_2/\|s_b\|_2$.
In case (i), fix $0<B\le b_{\max}$ and assume $B\sup_{b,x}|s_b(x)|<1$,
$\inf_b(bc_b)'>0$ and $\delta_B<1/2$ on $|b|\le B$, excluding the common null set.
In case (ii), fix $0<B<1/2$.

\textup{(a) Shared invariants.} For either density $p$, the local zeta
function of $\KL(q\|p)$ has a double pole at $-1/2$,
$F_N=\tfrac12\log N-\log\log N+O_{\mathbb P}(1)$ and $\E V_n^{\mathrm{tr}}\to1$.

\textup{(b) Total, marginal and within-fiber corrections.}
Uniformly for $0\le\rho\le1$,
\begin{align}
 n\E\I_{\mathrm{prod}}(\rho)&=1-\frac{1}{2\ell_n}+o(\ell_n^{-1}),
 &n\E\I(\rho)&=1+\frac{J_{\mathrm{shape}}-1/2}{\ell_n}+o(\ell_n^{-1}),\label{eq:fisher-total}\\
 \ell_n(n\E\I_{\parallel,T}-1)&\to-\tfrac12-J_{\mathrm{amp}},
 &\ell_n n\E\I_{\perp,T}&\to J_{\mathrm{shape}}+J_{\mathrm{amp}},\label{eq:fisher-T}\\
 \ell_n(n\E\I_{\parallel,T_*}-1)&\to-\tfrac12,
 &\ell_n n\E\I_{\perp,T_*}&\to J_{\mathrm{shape}}.\label{eq:fisher-Tstar}
\end{align}
Only the first formula in \eqref{eq:fisher-total} concerns the product model, for which
$\E_{\mathrm{prod}}s_0(X)=ab$ and $\I_{\perp,T}=0$.

\textup{(c) Moment bounds.} Both models satisfy \eqref{eq:leading} with
$\nu=1/2$, $\E V^{3/2}=O(n^{-3/2})$, $n\E G_g\to1$ and $n\E B_g\to1/2$.
\end{theorem}

Both models lose $1/(2\ell_n)$ in scaled squared speed from fiber volume.
The mixture gains $J_{\mathrm{shape}}/\ell_n$ within fibers of $T_*$.
Conditioning on $T$ instead transfers $J_{\mathrm{amp}}/\ell_n$ from the marginal to the
within-fiber term. The bound on $\delta_B$, the maximum sine of the angle between
$s_b$ and $s_0$, ensures exponential integrability (Lemma~\ref{lem:constants}).

At fixed $z$, $\sqrt n f_x\simeq-zs_b(x)$ varies through $-z(s_b-s_0)$.
Products of conditional residual moments are negligible at order $1/\ell_n$
(Lemma~\ref{lem:marked}). The limiting kernel averages to the $N(0,2)$ density
$\ph_{0,2}$ at $c_bz$ by \eqref{eq:gaussid}. Thus $\int_{zb>0}z^2\ph_{0,2}(c_bz)\dd z=c_b^{-3}$
weights $\|s_b-s_0\|_2^2=\|R_b\|_2^2+(c_b-1)^2$ in \eqref{eq:J}.
Fixing $c_bz$ removes the amplitude term (Appendices~\ref{app:null} and~\ref{app:generalproduct}).

\begin{corollary}[Accumulated action and training functional variance]\label{cor:action}
Under the assumptions of Theorem~\ref{thm:fisher}, successive unit-time insertions satisfy
\begin{gather}
\begin{aligned}
\mathbb E\mathcal C^{(N)}_{\mathrm{prod}}&=\tfrac12\log N
-\tfrac12\log\log N+o(\log\log N),\\
\mathbb E\bigl(\mathcal C^{(N)}-\mathcal C^{(N)}_{\mathrm{prod}}\bigr)
&=J_{\mathrm{shape}}\log\log N+o(\log\log N),
\end{aligned} \label{eq:action-diff}\\
\mathbb EV_n^{\mathrm{tr}}=1+\frac{-1/2+J_{\mathrm{shape}}}{\ell_n}
+o(\ell_n^{-1}), \label{eq:Vtr}
\end{gather}
where we set $J_{\mathrm{shape}}\coloneqq 0$ for the product model in \eqref{eq:Vtr}.
For the mixture, the expected cumulative within-fiber action is
$(J_{\mathrm{shape}}+J_{\mathrm{amp}})\log\log N$ for $T$ and
$J_{\mathrm{shape}}\log\log N$ for $T_*$, up to $o(\log\log N)$.
\end{corollary}

\begin{proof}
Terms before a fixed $n_0>B^{-2}$ contribute $O(1)$. Each uniform remainder
$r_n=o(\ell_n^{-1})$ contributes $\tfrac1{2n}\int_0^1r_n(\rho)\dd\rho=o((n\ell_n)^{-1})$.
Since $\sum_{n=n_0}^{N-1}(2n\ell_n)^{-1}=\log\log N+O(1)$, weighted Cesàro summation
yields \eqref{eq:action-diff} and the within-fiber estimates. For \eqref{eq:Vtr}, apply
\eqref{eq:fisher-total} at $\rho=1$ with $n-1$ observations and use
$\E V_n^{\mathrm{tr}}=n\E\I_{n-1,X_n}(1)$.
\end{proof}

\emph{Multiplicity and fiber volume.}
For $N(t,1)$ under standard normal sampling let $t=b\prod_{j=1}^{m-1}a_j$,
$m\ge1$ an integer, with independent uniform $b\in[-B,B]$ and $a_j\in[0,1]$.
The induced prior is proportional to $\{\log(B/|t|)\}^{m-1}$ and
$\zeta(s)=(B^2/2)^s/(2s+1)^m$. By Appendix~\ref{app:logderivative}, $n\E\I(\rho)$
uniformly in $\rho$ and $\E V_n^{\mathrm{tr}}$ both equal $1-(m-1)/(2\ell_n)+O(\ell_n^{-2})$.
Thus $\lambda=\nu=1/2$ for every $m$, yet
$\E\C^{(N)}=\tfrac12\log N-\tfrac{m-1}{2}\log\log N+O(1)$.
Our uniform product prior has $m=2$. Identical priors on $t$ give identical insertion cumulants.

\subsection{Separating Amplitude and Shape}\label{sec:features}

For $q$ uniform on three categories, the centered contrasts $e_1=\sqrt{3/2}(-1,0,1)$
and $e_2=(1,-2,1)/\sqrt2$ are orthonormal. We vary amplitude and shape independently
via $s_b=(1+\alpha b)e_1+\kappa b e_2$, so $c_b=1+\alpha b$ and $R_b=\kappa b e_2$.
At $\kappa=0$, $q(1+T_*s_0)$ depends only on $T_*$, so $\I_{\perp,T_*}=0$ while
$\I_{\perp,T}$ can be positive. The condition $(bc_b)'>0$ in Theorem~\ref{thm:fisher} requires
$|\alpha|B<1/2$, whereas \eqref{eq:J} is finite for $|\alpha|B<1$.
For a uniform prior, integrating $r\{(1+\alpha r)^{-3}+(1-\alpha r)^{-3}\}$ over $[0,B]$ yields
\begin{equation}\label{eq:categorical}
(J_{\mathrm{shape}},J_{\mathrm{amp}})=(\kappa^2,\alpha^2)\frac{B^2(1+\alpha^2B^2)}{(1-\alpha^2B^2)^2}.
\end{equation}
For $\kappa\ne0$, the within-fiber coefficients for $T$ and $T_*$ have ratio
$1+\alpha^2/\kappa^2$ (Section~\ref{sec:categorical}).

\subsection{The Third Cumulant and the Sign Constraint}\label{sec:cubic}

For $T=ab$, \eqref{eq:feat-cum3} splits the derivative $\I'$ into marginal, within-fiber
and coupling terms, $\I'=S_\parallel+S_\perp+S_\times$, where
\[
 S_\parallel\coloneqq-\cum_3(m_f),\qquad
 S_\perp\coloneqq-\E_{\pi_\rho}\kappa_f,\qquad
 S_\times\coloneqq-3\Cov(m_f,v_f).
\]
The minus signs follow from \eqref{eq:speed}.
By \eqref{eq:feat-par}--\eqref{eq:feat-perp}, $\I_\parallel'=S_\parallel+2S_\times/3$
and $\I_\perp'=S_\perp+S_\times/3$.

\begin{theorem}[Third cumulant of the path score in the Gaussian mixture]\label{thm:cubic}
Under the assumptions of Theorem~\ref{thm:fisher}(ii), uniformly in $\rho\in[0,1]$,
\begin{align}
n^{3/2}\ell_n\,\E S_\parallel&\to M_\omega(B)
\coloneqq \frac3{\sqrt\pi}\int_0^B\bar\omega(r)\,\mathrm dr, \label{eq:cubic-M}\\
n^{3/2}\ell_n\,\E S_\perp&\to P_\omega(B)
\coloneqq \frac8{\sqrt\pi}\int_0^B\bar\omega(r)\mathbb E_{X\sim q}[R_r(X)^3]
\frac{\mathrm dr}r, \label{eq:cubic-P}\\
n^{3/2}\ell_n\,\E S_\times&\to Q_\omega(B)
\coloneqq \frac{12}{\sqrt\pi}\int_0^B\bar\omega(r)\mathbb E_{X\sim q}[X R_r(X)^2]
\frac{\mathrm dr}r. \label{eq:cubic-Q}
\end{align}
Consequently,
\begin{equation}\label{eq:cubic-R1}
\frac{\sqrt n\,\ell_n}B(R_{\mathrm{FD},\mathrm{mix}}-1)
\longrightarrow\frac{M_\omega(B)+P_\omega(B)+Q_\omega(B)}{3B}.
\end{equation}
The right side tends to $1/\sqrt\pi$ as $B\downarrow0$.
For the Gaussian product model with mean $ab$,
$n^2\E\I'_{\mathrm{prod}}(\rho)\to-3$ uniformly in $\rho$, and
$n(R_{\mathrm{FD},\mathrm{prod}}-1)\to-1$.
\end{theorem}

Equation~\eqref{eq:cubic-R1} follows from \eqref{eq:R1}, $\int_0^1(1-\rho)^2\dd\rho=1/3$ and $\E V\sim1/n$.

\emph{The two sign branches.}
Since $a\ge0$, $z$ and $b$ have the same sign. Both factors of the marginal integrand,
$\E[X^2R_b(X)]=b$ and $z(z^2/4-1/2)\ph_{0,2}(z)$, change sign under reflection.
The second integrates to $1/(2\sqrt\pi)$ over $z>0$, so both branches contribute positively.
The product model shares the constraint but lacks this residual.
Appendix~\ref{app:third} proves the theorem and gives the limit conditional on the data.
As $B\downarrow0$ after $n\to\infty$, $M_\omega=3B/\sqrt\pi+O(B^3)$ and
$P_\omega,Q_\omega=O(B^3)$. The marginal term thus dominates at third order.

\emph{Normal location.}
For $N(w,1)$ with a normal prior and standard normal data, $\pi_\rho=N(h,s^2)$ gives
$\I'=-3s^4(x-h)^2-s^6$. Since $ns^2,\E(x-h)^2\to1$ uniformly in $\rho$,
$n^2\E\I'\to-3$ and $n(R_{\rm FD}-1)\to-1$, as in the product model.

\section{Implications for Posterior Approximation and Predictive~Criteria}\label{sec:implications}

We quantify the cost of updating a marginal posterior and derive corrections to WAIC and IJ.

\subsection{Updating Only the Distribution of a Collective Variable}

\begin{corollary}[Loss from coarse-grained updates]\label{cor:projection}
Under the assumptions of Theorem~\ref{thm:fisher}, the optimal
coarse-grained updates in the mixture satisfy
\[
\mathbb EK_T(1)=\frac{J_{\mathrm{shape}}+J_{\mathrm{amp}}}{2n\ell_n}
+o\Bigl(\frac1{n\ell_n}\Bigr),\qquad
\mathbb EK_{T_*}(1)=\frac{J_{\mathrm{shape}}}{2n\ell_n}
+o\Bigl(\frac1{n\ell_n}\Bigr),
\]
and $K_T\equiv0$ for the product model with $T=ab$.
In the Gaussian mixture, $T=T_*$ and
\begin{equation}\label{eq:projection-cubic}
n^{3/2}\ell_n\,\mathbb E\bigl\{K_T(1)-\tfrac12\mathcal I_{\perp,T}(0)\bigr\}
\to\frac{2P_\omega(B)+Q_\omega(B)}6.
\end{equation}
\end{corollary}

The remainder in \eqref{eq:projection} is $O_{L^1}(n^{-2})$ (Appendix~\ref{app:projection}).
Summing one-step losses from exact posteriors recovers the leading within-fiber terms in
Corollary~\ref{cor:action} and excludes error propagation.

\subsection{The WAIC Variance Penalty}\label{sec:penalty}

For the Gaussian mixture at $B=0.2$, prior weight $1+Cb^2$ gives $J_\omega\simeq0.020134+0.00040358C$.
The sign reversal in \eqref{eq:Vtr} occurs near $C=1189$, an extreme case with endpoint weight
about $49$ times that at zero. The sign can differ at finite $n$ (Section~\ref{sec:gaussian-num}).

\subsection{Covariance Approximations to Gibbs Leave-One-Out~Loss}\label{sec:gibbsbias}

For the Gaussian mixture, Theorem~\ref{thm:cubic} and \eqref{eq:pcic} give the expected IJ bias
\begin{equation}\label{eq:pcic-mix}
\mathbb E(G_{\mathrm{IJ}}-G_{\mathrm{LOO}})
=\frac{M_\omega(B)+P_\omega(B)+Q_\omega(B)}{2n^{3/2}\ell_n}
+o(n^{-3/2}\ell_n^{-1}).
\end{equation}
For the product model, $\E(G_{\rm IJ}-G_{\rm LOO})=-3/(2n^2)+o(n^{-2})$. The absolute bias ratio
(mixture to product) grows as $\Theta(\sqrt n/\log n)$. Individual errors can have either sign.

Put $D\coloneqq G_{\rm IJ}-G_{\rm LOO}$ and $\Delta_{\rm KL}\coloneqq\KL(\pi_1\|\pi_0)-\KL(\pi_0\|\pi_1)$.
For absolutely continuous $\I'$, integration by parts in \eqref{eq:action} and \eqref{eq:pcic} gives
\[
D-\tfrac12\I'(1)=-\tfrac12\int_0^1s^2\Psi^{(4)}(s)\dd s,\qquad
D-3\Delta_{\rm KL}=\int_0^1s^2(1-s)\Psi^{(4)}(s)\dd s.
\]
The factor three reflects the integrated weights of $\I'$ in $D$ and $\Delta_{\rm KL}$, namely $1/2$ and $1/6$.
With $H_{4,n}\coloneqq\sup_s\E|\Psi^{(4)}(s)|$, the respective mean absolute errors are bounded by $H_{4,n}/6$ and $H_{4,n}/12$.
Under Proposition~\ref{prop:leading}, $|\cum_{4,\pi_s}(f_x)|\le19\E_{\pi_s}|f_x|^4$ and the tilted fourth moment bound give $H_{4,n}=O(n^{-2})$.
For standard normal data and fixed support, $H_{4,n}=o(n^{-2})$ in both Gaussian models (Appendices~\ref{gf:normalization} and~\ref{app:nullresponse}), so both bounds are $o(|\E D|)$.
Averaging over deletions preserves biases by exchangeability and bounds by the triangle inequality.

\subsection{Practical Consequences}\label{sec:practical}

First, the expected WAIC penalty can differ appreciably from $2\nu$ even in large samples.
For the Gaussian mixture with standard normal data and a uniform prior on the parameter rectangle with $B=0.2$,
\eqref{eq:Vtr} predicts a penalty about $9\%$ below $2\nu=1$ at $n=10^6$.
Under local separation, $1+\Phi$ can exceed $d=2$ (Proposition~\ref{prop:local-separation}).

Second, the IJ bias can have opposite signs at identical $(\lambda,m,\nu)$. The correction $-\I'(1)/2$
uses only the full-data posterior. Dropping the common $\log q(x)$ shift leaves the error unchanged.
For standard normal data and fixed support, the corrected IJ has mean absolute error $o(n^{-2})$ in both models, excluding Monte Carlo error.

Third, calibration depends on the prior and the null model. In the Gaussian mixture with $T=ab$,
$n\E\I_{\perp,T}(0)\sim J_\omega(B)/\ell_n$ for standard normal data at fixed $B$.
Under local separation the limit is $\Phi>0$, yet even a single Gaussian with the same mean gives a positive limit.

\section{Numerical Experiments and Learning Curves}\label{sec:numerics}

We compare the response laws with simulations and relate the within-fiber response to the learning curve
(see \hyperlink{code-availability}{Code availability}). Unless specified, priors are uniform and $B=0.2$ in Gaussian models.
Parentheses in Tables~\ref{tab:direct}--\ref{tab:changes} give one Monte Carlo standard error (SE) in the last digits, excluding numerical approximation error.

\subsection{Paired Comparisons for Standard Normal Data}\label{sec:gaussian-num}

We fit both models to the same continuous samples from 16 independent scrambled
Sobol designs of size 32. We integrate the likelihood in $(z,\log|b|)$ and use
24 Gauss--Hermite nodes for $x$. Both endpoint posteriors enter the IJ error \eqref{eq:pcic}.

\begin{table}[!htbp]
\centering\footnotesize
\renewcommand{\arraystretch}{1.1}
\setlength{\tabcolsep}{3pt}
\begin{tabular*}{\linewidth}{@{\extracolsep{\fill}}rcccccc@{}}
\toprule
&\multicolumn{2}{c}{Quadratic response}&\multicolumn{2}{c}{Gaussian mixture}&\multicolumn{2}{c}{Product model}\\
\cmidrule(lr){2-3}\cmidrule(lr){4-5}\cmidrule(l){6-7}
$\log_2 n$ & Paired gap & Within fibers & Third cumulant & IJ bias & IJ bias & $n^2\E D$\\
\midrule
10 & $-0.0044(3)$ & $0.00177(1)$ & $0.0017(6)$ & $0.0197(6)$ & $-0.10445(43)$ & $-0.900(4)$\\
12 & $-0.0012(5)$ & $0.00391(3)$ & $0.1361(4)$ & $0.1484(4)$ & $-0.08758(10)$ & $-1.099(1)$\\
14 & $0.0027(9)$ & $0.00639(11)$ & $0.2498(6)$ & $0.2573(6)$ & $-0.06059(10)$ & $-1.196(2)$\\
16 & $0.0048(5)$ & $0.00843(12)$ & $0.3269(8)$ & $0.3311(8)$ & $-0.03856(5)$ & $-1.254(2)$\\
18 & $0.0071(4)$ & $0.01009(18)$ & $0.3733(11)$ & $0.3756(11)$ & $-0.02339(3)$ & $-1.294(2)$\\
20 & $0.0101(9)$ & $0.01130(14)$ & $0.3999(5)$ & $0.4011(5)$ & $-0.01376(1)$ & $-1.324(1)$\\
\midrule
Limit & $0.0201$ & $0.0201$ & $0.3694$ & $0.3694$ & $0$ & $-1.5$\\
\bottomrule
\end{tabular*}
\caption{Standard normal data. The first two estimates are $n\ell_n\E(V_{\rm mix}-V_{\rm prod})$ and
$n\ell_n\E\I_{\perp,T}(0)$. We scale the third cumulant $\E\I'(0)$ by $n^{3/2}\ell_n$ and both IJ biases by $2n^{3/2}\ell_n$.
The product bias vanishes on this scale but has a nonzero limit on the $n^2$ scale.}
\label{tab:direct}
\end{table}

Both quadratic estimates in Table~\ref{tab:direct} reach about half their limit at $2^{20}$.
The IJ biases have opposite estimated signs throughout, as predicted by \eqref{eq:pcic-mix}.
At $2^{20}$ only the marginal term in \eqref{eq:cubic-M}--\eqref{eq:cubic-Q} exceeds its limit,
with $(0.3819,0.0037,0.0144)$ versus $(0.3385,0.0127,0.0182)$.
The scaled correction in \eqref{eq:cubic-R1} overshoots by $20\%$,
while $n(R_{\rm FD}-1)$ in the product model is within $2\%$ of $-1$.

\begin{figure}[!htb]
\centering\includegraphics[width=.98\linewidth]{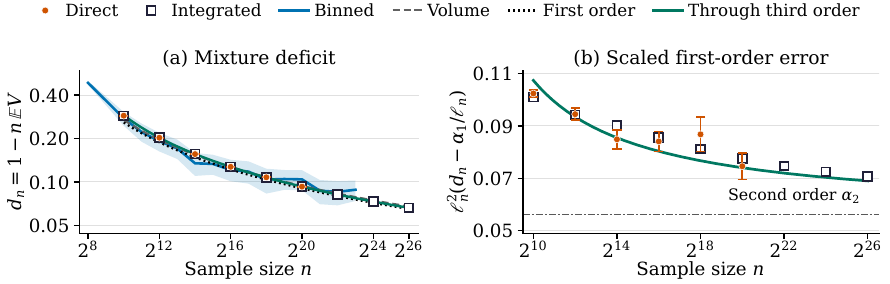}
\caption{Standard normal data, continuous test observations. (a) Direct estimates ($\pm1$ SE),
conditional integration (squares) and 64 binned paths (width $0.025$, pointwise $95\%$ bootstrap
intervals). (b) Scaled first-order error. SEs over residual directions ($\le3.1\times10^{-8}$
in (a)) fit inside the squares and exclude quadrature and truncation errors.}
\label{fig:singular}
\end{figure}

\emph{Finite-sample corrections.} At $2^{20}$ the direct estimate of $d_n\coloneqq1-n\E V$
lies 6.5 SEs below $1/(2\ell_n)$ and 14.9 SEs above $(1/2-J_1(B))/\ell_n$.
For the asymptotic expansion $d_n=\sum_{j=1}^k\alpha_j/\ell_n^j+O(\ell_n^{-k-1})$
(Appendix~\ref{gf:invlog}), direct quadrature gives
$(\alpha_1,\ldots,\alpha_4)\simeq(0.47987,0.05618,0.09497,0.06899)$
in the mixture and $(0.5,0.00685,0.07353,0.01705)$ in the product model.

\emph{Conditional integration.} This calculation uses separate sampling and likelihood code. We project the log likelihood ratio for one observation
onto Hermite polynomials in $x$ under the standard normal law. We integrate out the
sample mean and residual sum of squares by quadrature, averaging over 384 random residual
directions per size through $2^{20}$ and 24 thereafter. On 32 shared directions per size
through $2^{20}$, raising the degree from 14 to 20 and refining the quadrature changed
estimates by less than $10^{-8}$. The methods agree within 1.5 SEs of the direct estimate at all six common sizes. Refining the direct grid at $2^{20}$ shifts the estimate by less than $0.003$ SE.

At $2^{20}$ the second and third terms raise the prediction from $0.090166$ to $0.092779$,
closing $95\%$ of the gap to the integrated estimate $0.092904$ (Figure~\ref{fig:singular}).
The product deficit exceeds $1/(2\ell_n)$ by $0.000757$ ($0.000751$ through fourth order),
partly offsetting the $0.001802$ drop from product to mixture. Conditional integration puts
$n\ell_n\E(V_{\rm mix}-V_{\rm prod})/J_1(B)$ at $0.48$ there and $0.64$ at $2^{26}$.

At $2^{10}$ the third-order prediction already exceeds the direct estimate by 3.6 SEs,
and the fourth term adds $0.00581$. At the seven sizes from $2^{14}$ to $2^{26}$,
relative errors against conditional integration are below $0.3\%$ at third order
and $0.12\%$ at fourth order.

\begin{table}[!htbp]
\centering\footnotesize
\renewcommand{\arraystretch}{1.1}
\setlength{\tabcolsep}{1.7pt}
\begin{minipage}[t]{.317\linewidth}
\centering
\begin{tabular*}{\linewidth}[t]{@{\extracolsep{\fill}}rcc@{}}
\toprule
\multicolumn{3}{c}{(a) WAIC penalty}\\
\midrule
$C$ & First order & Estimate\\
\midrule
$0$ & $0.9094$ & $0.90670(15)$\\
$1189$ & $1.0000$ & $0.98373(30)$\\
$1500$ & $1.0237$ & $0.98650(31)$\\
\bottomrule
\end{tabular*}
\end{minipage}\hfill
\begin{minipage}[t]{.66\linewidth}
\centering
\begin{tabular*}{\linewidth}[t]{@{\extracolsep{\fill}}lccccc@{}}
\toprule
\multicolumn{6}{c}{(b) IJ bias and mean absolute error (MAE), in $10^{-6}$}\\
\midrule
&&\multicolumn{2}{c}{MAE per deletion}&\multicolumn{2}{c}{MAE of average}\\
\cmidrule(lr){3-4}\cmidrule(l){5-6}
Model & Bias & IJ & Corrected & IJ & Corrected\\
\midrule
Mixture & $0.062(120)$ & $4.23(35)$ & $0.108(8)$ & $0.533(73)$ & $0.105(9)$\\
Product & $-0.816(49)$ & $4.19(36)$ & $0.104(8)$ & $0.816(49)$ & $0.103(9)$\\
\bottomrule
\end{tabular*}
\end{minipage}
\caption{Standard normal data. (a) Equation~\eqref{eq:Vtr} and training penalty for prior weight $1+Cb^2$
(512 samples of size $10^6$). (b) IJ bias and MAEs before and after subtracting $\I'(1)/2$
(32 samples of size 1,025). The last pair averages over deletions first.}
\label{tab:practical}
\end{table}

For $C=0$ in Table~\ref{tab:practical}(a), the WAIC discrepancy falls from 18 SEs to 0.58
at third order ($0.90679$). At fourth order both values round to $0.90670$.
At $C=1500$ the first-order formula \eqref{eq:Vtr} predicts a penalty above one, yet the estimate is below one.

The IJ correction reduces per-deletion MAE by about $97\%$ in both models. Averaging allows
cancellation, reducing the gain (Table~\ref{tab:practical}(b)). These 32 samples do not resolve
the sign of the mixture bias. With 104 Gauss--Hermite nodes and the samples of Table~\ref{tab:direct},
$n^2\E|D-\I'(1)/2|$ falls by about a third in both models from $2^{10}$ to $2^{20}$.

\subsection{Amplitude and Shape in a Categorical Mixture}\label{sec:categorical}

All six settings in Table~\ref{tab:categorical} use the same 1,024 multinomial samples,
the exact likelihood and all three test outcomes. Theorem~\ref{thm:fisher} applies since
$B\sup |s_b|\le0.3(1.3\sqrt{3/2}+0.3\sqrt2)<1$, $(bc_b)'\ge0.4$ and
$\delta_B\le0.3/\sqrt{0.7^2+0.3^2}<1/2$.

\begin{table}[!htbp]
\centering\footnotesize
\renewcommand{\arraystretch}{1.1}
\setlength{\tabcolsep}{2.5pt}
\begin{tabular*}{\linewidth}{@{\extracolsep{\fill}}cccccccc@{}}
\toprule
&&\multicolumn{2}{c}{Paired gap}&\multicolumn{2}{c}{Within fibers of $T$}&\multicolumn{2}{c}{Within fibers of $T_*$}\\
\cmidrule(lr){3-4}\cmidrule(lr){5-6}\cmidrule(l){7-8}
$B$ & $(\alpha,\kappa)$ & Estimate & Limit & Estimate & Limit & Estimate & Limit\\
\midrule
$0.3$ & $(0,1)$ & $0.05596(695)$ & $0.0900$ & $0.06359(190)$ & $0.0900$ & $0.06359(190)$ & $0.0900$\\
$0.3$ & $(1,1)$ & $0.06841(801)$ & $0.1185$ & $0.13390(381)$ & $0.2369$ & $0.07588(250)$ & $0.1185$\\
$0.3$ & $(1,0)$ & $0.00140(251)$ & $0$ & $0.07209(184)$ & $0.1185$ & $0$ (exact) & $0$\\
\midrule
$0.04$ & $(0,1)$ & $0.000787(852)$ & $0.001600$ & $0.001041(25)$ & $0.001600$ & $0.001041(25)$ & $0.001600$\\
$0.04$ & $(1,1)$ & $0.000939(914)$ & $0.001608$ & $0.002076(50)$ & $0.003215$ & $0.001039(25)$ & $0.001608$\\
$0.04$ & $(1,0)$ & $0.000163(294)$ & $0$ & $0.001038(25)$ & $0.001608$ & $0$ (exact) & $0$\\
\bottomrule
\end{tabular*}
\caption{Categorical mixture at $n=2^{28}$ with the quadratic scaling of Table~\ref{tab:direct}.
The limits from \eqref{eq:categorical} are $J_{\rm shape}$,
$J_{\rm shape}+J_{\rm amp}$ and $J_{\rm shape}$, respectively.}
\label{tab:categorical}
\end{table}

At $\alpha=0$, $T=T_*$. At $\kappa=0$, fixing $T_*$ removes all within-fiber variation.
For $\alpha=\kappa=1$ the response ratio for $T$ versus $T_*$ converges to two for either $B$.
We obtain $1.765(14)$ at $B=0.3$ and $1.998(1)$ at $B=0.04$, where each response
reaches only two thirds of its limit.

\subsection{Fixed Separation and Local Alternatives}\label{sec:learning-num}

\begin{figure}[!htbp]
\centering\includegraphics[width=.96\linewidth]{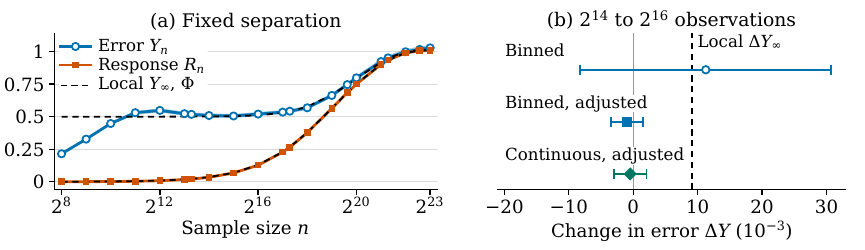}
\caption{Fixed separation ($a_0=1/2$, $b_*=0.1$, $B=0.2$). (a) Unadjusted estimates on 8,192 binned
paths. (b) Paired changes with control variate adjustment where indicated.
Shading and bars give $\pm1.96$ SEs. Dashed lines show local predictions.}
\label{fig:numerics}
\end{figure}

To interpret Figure~\ref{fig:numerics}, we derive a joint local limit for $R_n\coloneqq n\E\I_{\perp,T}(0)$ and $Y_n\coloneqq n\E B_g$.

\begin{proposition}[Local separation and shrinking support]\label{prop:local-separation}
In the Gaussian mixture, fix $0<a_0<1$ and $0<b_0<B_0$. Set
$\delta\coloneqq n^{-1/4}$, $b_*\coloneqq b_0\delta$ and $B_n\coloneqq B_0\delta$.
Draw continuous training and fresh observations independently from
$q_n\coloneqq (1-a_0)\ph+a_0\ph(\cdot-b_*)$. For the prior, restrict a fixed positive $C^1$
weight $\varphi$ to $[0,1]\times[-B_n,B_n]$ and normalize.
Put $m_0\coloneqq a_0 b_0$, $d_0\coloneqq m_0^2/\sqrt2$, $\eta_0\coloneqq m_0(b_0-m_0)/\sqrt2$ and
$\eta_+\coloneqq m_0(B_0-m_0)/\sqrt2$. On the true mean fiber $ab=m_0\delta$,
$\eta\coloneqq \sqrt{n/2}\,a(1-a)b^2$ ranges from $0$ to $\eta_+$. For $Z\sim N(\eta_0,1)$ define
\[
 P_Z(\dd\eta)\propto
 \varphi\!\left(\frac{m_0^2}{m_0^2+\sqrt2\eta},0\right)
 \frac{e^{-(\eta-Z)^2/2}}{\eta+d_0}\,\mathbf1_{[0,\eta_+]}(\eta)\dd\eta,
 \qquad \Phi\coloneqq \E_Z\V_{P_Z}(\eta).
\]
For $T=ab$, we obtain
\begin{equation}\label{eq:local-separation}
\begin{aligned}
 n\E\I_{\parallel,T}(0)&\longrightarrow 1, &
 n\E\I_{\perp,T}(0)&\longrightarrow\Phi,\\
 \E V_n^{\mathrm{tr}}&\longrightarrow 1+\Phi, &
 n\E B_g&\longrightarrow Y_\infty
 =\tfrac12\{1+\E_Z(\E_{P_Z}\eta-\eta_0)^2\}.
\end{aligned}
\end{equation}
Convergence is uniform on compact subsets of $\{(a_0,b_0,B_0):0<a_0<1,\ 0<b_0<B_0\}$.
If $\varphi$ is $C^2$ with $\partial_b\varphi(a,0)=0$ for all $a$, as for a uniform prior,
then $Y_n=Y_\infty+O(n^{-1/2})$ uniformly on the same sets.
With $M(z)\coloneqq \E_{P_z}\eta$,
\begin{equation}\label{eq:stein}
 Y_\infty=\Phi+\tfrac12\E[(M(Z)-Z)^2]>(1+\Phi^2)/2\ge\max\{1/2,\Phi\}.
\end{equation}
\end{proposition}
The variance score $Z_2\coloneqq n^{-1/2}\sum_i H_2(X_i-m_0\delta)$, with
$H_2(y)\coloneqq(y^2-1)/\sqrt2$, converges in law to $Z$ under $q_n$.
Appendix~\ref{app:local} proves \eqref{eq:local-separation} and the rate.
For \eqref{eq:stein}, put $G\coloneqq Z-\eta_0$ and $M=M(Z)$.
The exponential tilt implies $M'(z)=\V_{P_z}(\eta)$.
By Gaussian integration by parts, $\Cov(M,Z)=\E[GM]=\E M'(Z)=\Phi$,
the effective degrees of freedom of $M$ \citep{stein1981,efron2004}.
Expanding the square yields $\E(M-\eta_0)^2=\E(M-Z)^2+2\Phi-1$, proving the identity.
By Cauchy--Schwarz, $\E(M-\eta_0)^2\ge\Phi^2$, with equality only if $M=\eta_0+\Phi G$,
which is impossible because $M$ is bounded and $\Phi>0$. In the limiting experiment
$M'(Z)+(M-Z)^2/2$ is unbiased for $Y_\infty$.

With a uniform prior, $a_0=1/2$ and $B_0=2b_0$, $\Phi^2/2$ accounts for at least
$90\%$ of $Y_\infty-1/2$ at $b_0=2,3,4,5$. This fraction vanishes as $b_0\downarrow0$
since $\Phi$ and $Y_\infty-1/2$ are both of order $b_0^4$. As $b_0\to\infty$,
$\Phi=1+8/b_0^4+O(b_0^{-8})$ (Appendix~\ref{app:local}).

\emph{Sensitivity and detection.}
Under the single Gaussian $h_n\coloneqq N(m_0\delta,1)$ with the same mean as $q_n$,
$Z_2\Rightarrow N(0,1)$ and $R_n$ still has a positive limit, $\E_{Z\sim N(0,1)}M'(Z)$.

\begin{corollary}[Local power against a single Gaussian]\label{cor:power}
Let $z_\alpha$ be the upper $\alpha$ quantile of $N(0,1)$, $0<\alpha<1$.
For testing $h_n$ against $q_n$, every sequence of tests $\psi_n$ with
$\limsup_n\E_{h_n^{\otimes n}}\psi_n\le\alpha$ satisfies
\[
  \limsup_n\E_{q_n^{\otimes n}}\psi_n\le\Pr\{N(0,1)>z_\alpha-\eta_0\}.
\]
The test that rejects when $\sum_i\{(X_i-\bar X)^2-1\}/\sqrt{2n}>z_\alpha$
attains this bound.
\end{corollary}

See Appendix~\ref{app:local} for the proof and \citet{gu2018} for related tests.
Since $M'>0$, thresholding $M(Z)$ is equivalent to thresholding $Z$.
In contrast, $n\E_x[\I_{\perp,T}(0)\mid D_n]\Rightarrow M'(Z)$, which vanishes in either tail
as $P_Z$ concentrates at an endpoint. Rejecting for large $M'(Z)$ misses large positive scores.
At $(a_0,b_0,B_0)=(1/2,1.6,3.2)$ this gives $9.3\%$ limiting power at level $5\%$,
compared with $11.7\%$ for the variance score.

\emph{Local alternatives.}
Ten of twelve estimates in Table~\ref{tab:local}(a) are within two SEs of their limits
(maximum $2.3$ SEs). At $b_0=5$ all estimated WAIC penalties exceed two.

\begin{table}[!htbp]
\centering\footnotesize
\renewcommand{\arraystretch}{1.1}
\begin{tabular*}{.94\linewidth}{@{\extracolsep{\fill}}clcccc@{}}
\toprule
(a) $b_0$

& Quantity & $n=2^{16}$ & $n=2^{18}$ & $n=2^{20}$ & Limit\\
\midrule
$2$ & $R_n$ & $0.2620(21)$ & $0.2665(29)$ & $0.2619(59)$ & $0.2669$\\
$3$ & $R_n$ & $0.6809(65)$ & $0.7028(87)$ & $0.7089(169)$ & $0.6842$\\
$4$ & $R_n$ & $0.9333(42)$ & $0.9368(58)$ & $0.9235(133)$ & $0.9348$\\
$5$ & $\E V_n^{\rm tr}$ & $2.0066(16)$ & $2.0094(15)$ & $2.0095(27)$ & $2.0072$\\
\bottomrule
\end{tabular*}\par\smallskip
\begin{tabular*}{.94\linewidth}{@{\extracolsep{\fill}}lcccc@{}}
\toprule
(b) Training

& $n=2^{14}$ & $n=2^{16}$ & $n=2^{18}$ & $n=2^{20}$\\
\midrule
Continuous & $0.755(4)$ & $0.723(3)$ & $0.705(7)$ & $0.696(9)$\\
Binned & $0.776(49)$ & $0.750(70)$ & $0.722(101)$ & $0.775(150)$\\
\bottomrule
\end{tabular*}
\caption{Local alternatives with $a_0=1/2$ and $B_0=2b_0$. (a) Continuous estimates use
1,024, 512 and 128 samples, respectively. (b) For $\sqrt n\,(Y_n-Y_\infty)$ at $b_0=1.6$, we use 64,000 binned samples
or 24 Sobol scrambles of 512 continuous samples, each paired with its reflection
$(2m_0\delta-X_i)_i$ about the true mean. Both rows use the continuous limit.}
\label{tab:local}
\end{table}

\FloatBarrier
Binning the same data changes each response estimate by less than a tenth of its
continuous-data SE. Across 135 binned settings with $a_0=1/2$ and sample sizes up to
$2^{32}$, the median absolute discrepancy from $\Phi$ is below $0.001$.
The largest relative gap occurs at $(b_0,B_0,n)=(1,4/3,2^{16})$, where the estimate
falls $3.0\times10^{-4}$ below $\Phi\simeq0.00708$ ($4.3\%$, about 18 SEs).

The continuous estimates in Table~\ref{tab:local}(b) are consistent with the
$O(n^{-1/2})$ bound for $Y_n-Y_\infty$. Fixed bin widths can change the limit.
Here and in Table~\ref{tab:changes} we subtract the zero-mean control variate
$(U_n^2-1)/2$ from $nB_g$, where $U_n$ is the standardized sum of observations
or bin centers under $q$.

\emph{Fixed separation.}
For $(b_*,B)=N^{-1/4}(b_0,B_0)$ and $n=\lfloor tN\rfloor$, \eqref{eq:local-separation}
and continuity give
$(R_n,Y_n)=(\Phi,Y_\infty)(t^{1/4}b_0,t^{1/4}B_0)+o(1)$
uniformly on compact $t$-intervals in $(0,\infty)$ as $N\to\infty$.
In Figure~\ref{fig:numerics}(a), $(b_*,B)=(0.1,0.2)$ stays fixed as $n$ increases.
The local parameters $n^{1/4}(b_*,B)$ equal $(j,2j)$ at $n=(10j)^4$ and eventually
leave every compact set.

\emph{Decomposing the change in error.}
To explain the gap in Figure~\ref{fig:numerics}(b), tilt the predictive density $p$
to $p^\dagger\propto e^{tx}p$ with mean $\E_q X$. Since $\log(p^\dagger/p)$ is
affine, its expectations under $q$ and $p^\dagger$ agree. Thus
\begin{equation}\label{eq:tilt}
 n\KL(q\|p)=\underbrace{n\KL(p^\dagger\|p)}_{\text{mean adjustment}}
             +\underbrace{n\KL(q\|p^\dagger)}_{\text{remaining error}}.
\end{equation}
Under Proposition~\ref{prop:local-separation}, the terms converge in expectation
to $1/2$ and $Y_\infty-1/2$, with errors $O(n^{-1/2})$ under the extra prior
condition (Appendix~\ref{app:local}). Tilting can also change higher moments.

\begin{table}[!htbp]
\centering\footnotesize
\renewcommand{\arraystretch}{1.1}
\setlength{\tabcolsep}{2.5pt}
\begin{tabular*}{\linewidth}{@{\extracolsep{\fill}}lcrrrrrr@{}}
\toprule
&&\multicolumn{2}{c}{Response}&\multicolumn{2}{c}{Scaled error}&\multicolumn{2}{c}{Components of $\Delta Y$}\\
\cmidrule(lr){3-4}\cmidrule(lr){5-6}\cmidrule(l){7-8}
Training & $b_*/B$ & $\Delta R$ & $\Delta\Phi$ & $\Delta Y$ & $\Delta Y_\infty$ & Mean cost & Remaining\\
\midrule
\multicolumn{8}{@{}l}{\emph{(a) From $2^{14}$ to $2^{16}$ observations}}\\
Continuous & $1/2$ & $93.01(25)$ & $93.13$ & $-0.46(129)$ & $9.15$ & $-9.43(127)$ & $8.96(18)$\\
Binned & $1/2$ & $92.81(25)$ & $93.13$ & $-0.95(128)$ & $9.15$ & $-10.19(126)$ & $9.23(19)$\\
Binned & $1/4$ & $206.61(174)$ & $206.27$ & $73.69(278)$ & $78.62$ & $-5.68(127)$ & $79.37(251)$\\
Binned & $3/4$ & $33.41(4)$ & $33.45$ & $-4.58(164)$ & $7.15$ & $-11.61(163)$ & $7.03(6)$\\
\midrule
\multicolumn{8}{@{}l}{\emph{(b) From $10^4$ to $20^4$ observations}}\\
Binned & $1/2$ & $244.46(74)$ & $244.68$ & $12.96(199)$ & $38.89$ & $-25.62(185)$ & $38.58(69)$\\
\bottomrule
\end{tabular*}
\caption{Paired changes ($10^{-3}$ units) at $a_0=1/2$, $b_*=0.1$ on 8,192 paths per method. $\Delta\Phi$ and
$\Delta Y_\infty$ compare endpoint limits. The control variate adjusts mean cost and total.}
\label{tab:changes}
\end{table}

\FloatBarrier
Using unrounded estimates for Table~\ref{tab:changes}, we find that $\Delta R$ agrees with $\Delta\Phi$ within 1.3 SEs and the change in remaining error with $\Delta Y_\infty$ within 1.9 SEs. The levels in Figure~\ref{fig:numerics}(a) show larger discrepancies.
The local limit $1/2$ misses the decline in mean cost, which nearly offsets the remaining increase at $b_*/B=1/2$ in (a).
The continuous $95\%$ interval for $\Delta Y$ includes zero but excludes $\Delta Y_\infty$.
The first two rows use independent paths. Separately, rebinning the continuous paths with the same control variate changes $\Delta Y$ by $0.06$ paired SEs.

\section{Discussion and Conclusions}\label{sec:discussion}

We have shown that $(\lambda,m,\nu)$ determine neither the first correction
to the expected WAIC penalty nor the sign of the asymptotic IJ bias for Gibbs
leave-one-out loss. Following the posterior as one observation enters the sample
reveals the source of the difference between the two Gaussian models.

For standard normal data, fiber volume gives both models the same logarithmic
correction. Only the mixture likelihood varies at fixed mean. This variation
adds $J_\omega(B)/\ell_n$ to the expected penalty and gives the same leading
term for $2n\E K_T(1)$, the scaled KL loss from updating only the marginal
posterior of the mean. The third cumulant of the path score explains why the
fluctuation--dissipation ratios approach one from opposite sides and why, for
large $n$, IJ overestimates Gibbs leave-one-out loss on average in the mixture
and underestimates it in the product model. Subtracting $\I'(1)/2$ reduces
the mean absolute error to $o(n^{-2})$ in both models without refitting.

When separation and prior width shrink as $n^{-1/4}$, the scaled expected
within-fiber response converges to $\Phi=\E M'(Z)$, the effective degrees of
freedom of the posterior mean of scaled excess variance. By \eqref{eq:stein},
the limit of $n\E B_g$ is $\Phi+\tfrac12\E[(M(Z)-Z)^2]$.
The response measures sensitivity to the variance score $Z$. The score itself
attains optimal local power against a single Gaussian with the same mean and
known unit variance.

\emph{Future directions.}
Proposition~\ref{prop:local-separation} gives uniform convergence on compact sets of local parameters.
A uniform error bound for the approximation in Figure~\ref{fig:numerics}(a) with fixed separation and prior support remains open.
A second problem is to quantify dissipation as a sampler tracks the posterior
\citep{sivak2012,ito2024}. The time-integrated third-order force correlations studied by \citet{blaber2020}
suggest examining how temporal dependence affects estimates of the third cumulant in the IJ correction.

\par\noindent\begin{minipage}{\linewidth}
\vspace*{.6\baselineskip}
\titlespacing*{\section}{0pt}{1.6ex}{.65ex}
\section*{Funding and acknowledgments}
The author received no third-party funding or support for this work.

The author formulated the research questions and directed the study.
Throughout the research, the author used ChatGPT (OpenAI) and Claude (Anthropic)
to explore conjectures, develop and refine mathematical arguments, review the
literature, implement and run numerical experiments, and draft and revise the
manuscript. These interactions contributed to the identification of asymptotic
scaling laws and the development of proof strategies. The author determined the
scope and interpretation of the results presented here and takes full
responsibility for the content of this paper.

\section*{Competing interests}
The author declares no competing interests.

\hypertarget{code-availability}{}\section*{Code availability}
The data and code used in this study are available from the author upon reasonable~request.

\end{minipage}\par
\FloatBarrier
\appendix
\setcounter{equation}{0}
\renewcommand{\theHequation}{S.\arabic{equation}}
\renewcommand{\theequation}{S.\arabic{equation}}
\section{Finite-Domain Foundations for the~Gaussian~Mixture}\label{app:gaussianfoundations}
For Theorems~\ref{thm:fisher} and~\ref{thm:cubic}, we express Gaussian mixture cumulants via
derivatives of a quadratic normalizer. We expand it on the finite domain and use
$\delta_B<1/2$ to average over the empirical field.

In Section~\ref{sec:class}(ii), take $\varphi_0\coloneqq \varphi(0,0)>0$ and $0<B\le b_{\max}<1/2$.
Bounds are uniform in $n,\rho$ for fixed $B$ and moment orders. With
$t=ab$, $z=\sqrt n\,t$, $r=|b|$, $\sigma=\operatorname{sgn}(z)$ and
$\ell=\ell_n$, the domain is
\[
 \mathcal D_n\coloneqq \{(z,r): |z|\leq B\sqrt n,\quad |z|/\sqrt n\leq r\leq B\},
 \qquad a=\frac{|z|}{\sqrt n r},\quad b=\sigma r,
\]
with measure $n^{-1/2}\dd z\dd r/r$. For $z\ne0$, define
\begin{align*}
 L_x(z,b)&\coloneqq \log(1+zs_b(x)/\sqrt n),& L_x^0(z,b)&\coloneqq zs_b(x)/\sqrt n,\\
 H_n(z,b)&\coloneqq \sum_{i=1}^n L_{X_i}(z,b),&
 Q_n(z,b)&\coloneqq zG_n(b)-\tfrac12z^2S(b),\\
 G_n(b)&\coloneqq n^{-1/2}\sum_i s_b(X_i),&
 S_n(b)&\coloneqq n^{-1}\sum_i s_b(X_i)^2.
\end{align*}
Here $S(b)\coloneqq \|s_b\|_2^2\ge1$. We use $Q_n$ for $H_n$ and $L_x^0$ for $L_x=-f_x$.
For $g\in C^1([-B,B])$ set $\mu\coloneqq g(0)$. Omitting the factor $n^{-1/2}$ gives the quadratic normalizer
\[
Z_n(g)\coloneqq \int_{\mathcal D_n}\varphi\left(\frac{|z|}{\sqrt n r},\sigma r\right)
 \exp\{zg(\sigma r)-z^2S(\sigma r)/2\}\dd z\frac{\dd r}{r}.
\]
Dividing by the Gaussian factor at $b=0$, we obtain the kernel $k_b$ and the correction $\Gamma_B$
\begin{equation}\label{eq:kernel}
\begin{aligned}
k_b(z;g)&\coloneqq \ph(z-\mu)\exp\{z(g(b)-\mu)-z^2(S(b)-1)/2\},\\
\Gamma_B(g)&\coloneqq \int_{\R}\int_0^B
 \{\omega(\sigma r)k_{\sigma r}(z;g)-k_0(z;g)\}\frac{\dd r}{r}\dd z.
\end{aligned}
\end{equation}
The approximate insertion log normalizer is
\[
 \widetilde\Psi(\rho)\coloneqq \log Z_n(G_n+\rho s_\bullet(x)/\sqrt n)-\log Z_n(G_n).
\]
Thus $\partial_\rho=n^{-1/2}D_x$, where
$D_xF(g)\coloneqq \left.\partial_u F(g+u s_\bullet(x))\right|_{u=0}$.
With $h(\mu)\coloneqq \E\log|N(\mu,1)|$ and
$c_{\varphi}\coloneqq \int_0^1\{\varphi(a,0)/\varphi_0-1\}\dd a/a$, Appendix~\ref{gf:fibers} shows that
\begin{equation}\label{eq:partition}
\frac{Z_n(g)}{\varphi_0\sqrt{2\pi}e^{\mu^2/2}}
 =\ell-h(\mu)+c_{\varphi}+\Gamma_B(g)+\varepsilon_n(g).
\end{equation}

\subsection{Bounds on Posterior Moments}\label{gf:moments}
Let $P$ interpolate linearly between $H_n$ and $Q_n$ and independently between $\rho L_x$ and $\rho L_x^0$.
For each fixed $k\ge0$, the posterior moments satisfy
\begin{equation}\label{eq:gf_moments}
 \sup_{0\leq\rho\leq1}\E\E_{P}|z|^k\leq C_k,
 \qquad \ell\geq\ell_0(\varphi).
\end{equation}
H\"older's inequality extends the bound to products with envelopes having sufficiently high moments.

\emph{Curvature.} The bound
\[
 1+ts_b(x)=1+a(e^{bx-b^2/2}-1)
 \geq \min(1,e^{bx-b^2/2})
\]
and the integral formula for $(e^u-1)/u$ imply
\begin{equation}\label{eq:gf_envelope}
 \frac{|s_b(x)|}{1+ts_b(x)}\leq h_0(x),\qquad
 h_0(x)\coloneqq C(1+|x|)e^{Cb_{\max}|x|+Cb_{\max}^2}.
\end{equation}
This holds from zero to $t$. Under $q$, $h_0(X)$ and the score derivative envelopes have all moments.

Let $\mathcal E_n$ be the event that at least $c_{\rm obs}n$ observations lie in $[1,2]$,
where $0<c_{\rm obs}<q([1,2])/2$. By Chernoff's inequality, $\Pr(\mathcal E_n^c)\le Ce^{-cn}$.
On $\mathcal E_n$ the exponent is uniformly concave in $z$.
Indeed, $s_b$ is uniformly positive and $1+ts_b$ is bounded above on $[1,2]$, so
$\partial_z^2H_n=-n^{-1}\sum_i s_b(X_i)^2/(1+ts_b(X_i))^2\le-c$.
The bound persists since $\partial_z^2 Q_n=-S(b)\le-1$ and both insertions are concave.

Set $\Lambda_n\coloneqq \sup_{|b|\leq b_{\max}}|G_n(b)|$, $\Lambda\coloneqq \Lambda_n+n^{-1/2}\sup_b|s_b(x)|$,
$\mathbb P_n h_0^2\coloneqq n^{-1}\sum_i h_0(X_i)^2$,
$W\coloneqq C+\mathbb P_n h_0^2+n^{-1}h_0(x)^2$ and $U\coloneqq 1+\Lambda+W$.
Every interpolated exponent $\mathcal H$ satisfies
\begin{equation}\label{eq:gf_sandwich}
 -\Lambda|z|-Wz^2/2\leq\mathcal H(z,b)\leq \Lambda|z|-cz^2
 \quad\text{on }\mathcal E_n.
\end{equation}
The lower bound is global. All fixed moments of $\Lambda,W,U$ are uniformly bounded.
For $\Lambda_n$, apply Rosenthal's inequality \citep{rosenthal1970} and Minkowski to
$\sup_b|G_n(b)|\le |G_n(0)|+\int_{-b_{\max}}^{b_{\max}}|G'_n(b)|\dd b$,
using Gaussian integrability of the score derivatives.

\emph{Normalization.} Write $Z$ for $Z_n(G_n)$ with $Q_n$ replaced by $\mathcal H$.
The prior is bounded below by a positive constant on some $[0,a_0]\times[-b_1,b_1]$.
For $|z|\le U^{-1}$, $|z|/(a_0\sqrt n)\le r\le b_1$, the exponent is bounded below
and the fiber length is at least $\ell/2$ for large $\ell$. Hence $Z\ge c\ell/U$.
For $|z|>K_0(\Lambda+1)$ with $K_0$ large, \eqref{eq:gf_sandwich} gives $\mathcal H\le-c'z^2$
on $\mathcal E_n$. The fiber length is at most $\ell$, so the unnormalized tail moment
is at most $C_k\ell$. Bounding $|z|^k$ directly elsewhere yields
\begin{equation}\label{eq:gf_polynomial}
 \E_P|z|^k\leq C_k\{(1+\Lambda)^k+U\}\quad\text{on }\mathcal E_n.
\end{equation}
On $\mathcal E_n^c$ we have $|z|\le b_{\max}\sqrt n$, and the Chernoff bound completes the proof of \eqref{eq:gf_moments}.

\subsection{Error of the Quadratic Approximation}\label{gf:transfer}
Replacing $H_n,L_x$ by $Q_n,L_x^0$ gives the following errors in the insertion cumulants.
\begin{equation}\label{eq:gf_transfercumulants}
 \sup_{\rho\in[0,1]}\E|\Psi'''(\rho)-\widetilde\Psi'''(\rho)|=O(n^{-2}),
 \qquad
 \sup_{\rho\in[0,1]}\E|\Psi''(\rho)-\widetilde\Psi''(\rho)|=O(n^{-3/2}).
\end{equation}
For the $j$th cumulant, the error is of smaller order than the correction scale $n^{-j/2}/\ell$.

\emph{Moment estimates.} By Taylor's formula with integral remainder and \eqref{eq:gf_envelope},
\[
 |H_n-Q_n|\leq \tfrac12 z^2\sup_b|S_n(b)-S(b)|
       +Cn^{-1/2}|z|^3\mathbb P_n h_0^3.
\]
Integrating in $b$ and applying Rosenthal's inequality to the centered
averages of $s_b^2$ and its derivative yields, for fixed $p$,
\[
 \left\|\sup_b|S_n-S|\right\|_{L^p(D_n)}=O(n^{-1/2}).
\]
Thus by Appendix~\ref{gf:moments}, uniformly over interpolations with $D_n,x$ included in the norms,
\begin{equation}\label{eq:gf_mixedtransfer}
\begin{aligned}
 \|H_n-Q_n\|_p&=O(n^{-1/2}),\\
 \|L_x\|_p+\|L_x^0\|_p&=O(n^{-1/2}),\\
 \|L_x-L_x^0\|_p&=O(n^{-1}).
\end{aligned}
\end{equation}
The last estimate uses $|\log(1+ts)-ts|\leq Ct^2h_0(x)^2$.

\emph{Cumulant estimates.} Along the interpolation from $Q_n$ to $H_n$,
the derivative of the third cumulant of $L_x$ is $\cum(H_n-Q_n,L_x,L_x,L_x)$.
By H\"older's inequality, the mean absolute derivative is $O(n^{-2})$, or $O(n^{-3/2})$ with two copies of $L_x$.
For $\Delta L\coloneqq L_x-L_x^0$ and $L_u\coloneqq L_x^0+u\Delta L$,
the derivative of the third cumulant of $L_u$ under the tilt $\rho L_u$ is
\[
 3\cum(\Delta L,L_u,L_u)+\rho\cum(\Delta L,L_u,L_u,L_u).
\]
Their mean absolute values are $O(n^{-2})$ and $O(n^{-5/2})$, respectively.
One fewer factor gives the second bound in \eqref{eq:gf_transfercumulants}.
The mixed bounds justify integration and give fourth cumulants of order $O_{L^1}(n^{-2})$
for both laws. Thus replacing the third derivative by its value at zero costs $O_{L^1}(n^{-2})$.

\subsection{Tail Bounds for the Empirical Field}\label{gf:tails}
Set $K_n\coloneqq 1+\sum_{j=0}^3\sup_{|b|\le b_{\max}}|G_n^{(j)}(b)|$. For some $c,C>0$ and all large $n$,
\begin{equation}\label{eq:gf_growth}
 \|K_n\|_p\leq C\sqrt p,\qquad 2\leq p\leq c\log n.
\end{equation}
Hence $\Pr(K_n>u)\le Ce^{-c'u^2}$ for $C\le u\le c''\sqrt{\log n}$.
For any $J_0>0$ and sufficiently large $M_{J_0}$, the event
$\mathcal B_n\coloneqq\{K_n\le M_{J_0}\sqrt{\log\ell}\}$ has
$\Pr(\mathcal B_n^c)=O(\ell^{-J_0})$ and $\sup_n\E[\mathbf1_{\mathcal B_n}e^{dK_n^2}]<\infty$
for small $d>0$.

\emph{Localization.} For $0\leq j\leq4$, $Y_{b,j}(X)\coloneqq \partial_b^j s_b(X)$ is centered.
Gaussian integration of its polynomial-times-exponential envelope yields
\[
 \sup_{|b|\leq b_{\max}}\|Y_{b,j}\|_p\leq Cp^r e^{Cb_{\max}^2p}
\]
for a fixed finite $r$.
For $Y_i=Y_{b,j}(X_i)$ and $p\ge4$, we symmetrize the sum and the centered sum of squares.
By the Rademacher moment bound and Minkowski,
\begin{align*}
 \left\|n^{-1/2}\sum_iY_i\right\|_p
 &\le C\sqrt p\,\left\|n^{-1}\sum_iY_i^2\right\|_{p/2}^{1/2},\\
 \left\|n^{-1}\sum_iY_i^2\right\|_{p/2}
 &\le \E Y_1^2+C\sqrt{p/n}\,\|Y_1\|_p^2.
\end{align*}
Indeed, conditional on the $Y_i$, the signed sums have variance proxies
$\sum_i Y_i^2$ and $\sum_i Y_i^4$, respectively.
The envelope bounds the last term for $4\le p\le c\log n$ with $c$ small.
Monotonicity covers smaller $p$. See \citet{pinelisutev1985} for related estimates.
Applying the supremum bound of Appendix~\ref{gf:moments} to $G_n^{(j)}$, $j\le3$,
and using Minkowski proves \eqref{eq:gf_growth}. Markov's inequality with $p$ proportional
to $u^2$ yields the tail bound. Integrating up to $M_{J_0}\sqrt{\log\ell}$
establishes the truncated exponential estimate.

\emph{Gaussian limit.} Since $\E_q s_b s_c=(e^{bc}-1)/(bc)$ (one at $bc=0$), the limit is
$G(b)=\sum_{k\ge1}b^{k-1}\Xi_k/\sqrt{k!}$ for independent $\Xi_k\sim N(0,1)$.
The score has finite second moment in $H^4$, so the Hilbert-space CLT and
$H^4\hookrightarrow C^3$ give convergence in $C^3$. Fernique's theorem gives
$\E e^{c\|G\|_{C^3}^2}<\infty$ for some $c>0$ \citep{ledoux1991}.

\subsection{The Finite-Fiber Expansion and Its Five Remainder Terms}\label{gf:fibers}
We prove \eqref{eq:partition} and bound the remainder and its first three derivatives.
Set $\mu=g(0)$, $K\coloneqq 1+\|g\|_{C^3}$, $N\coloneqq B\sqrt n$ and $r_0\coloneqq |z|/\sqrt n$.

\emph{Decomposition.} Separate the two axial terms from their interaction as follows.
\[
 \omega(b)=\frac{\varphi(0,b)}{\varphi_0},\qquad d(a)\coloneqq \frac{\varphi(a,0)-\varphi_0}{\varphi_0},\qquad
 r_{\varphi}(a,b)\coloneqq \frac{\varphi(a,b)}{\varphi_0}-\omega(b)-d(a).
\]
By prior smoothness, $|d(a)|\leq Ca$, $|r_{\varphi}(a,b)|\leq Ca|b|$, and $|\omega(b)-1|\leq C|b|$. With $b=\sigma r$, the remainder is $\varepsilon_n(g)=E_1+\cdots+E_5$, where
\begin{align}
 E_1&\coloneqq -\int_{|z|\leq N}\int_0^{r_0}(\omega(b)k_b-k_0)\frac{\dd r}{r}\dd z,\notag\\
 E_2&\coloneqq \int_{|z|\leq N}\int_{r_0}^{B}d(r_0/r)(k_b-k_0)\frac{\dd r}{r}\dd z,\notag\\
 E_3&\coloneqq \int_{|z|\leq N}\int_{r_0}^{B}r_{\varphi}(r_0/r,b)k_b\frac{\dd r}{r}\dd z,\notag\\
 E_4&\coloneqq -\int_{|z|\leq N}k_0\int_0^{r_0/B}d(a)\frac{\dd a}{a}\dd z,\notag\\
 E_5&\coloneqq -\int_{|z|>N}\left[k_0(\ell-\log|z|+c_{\varphi})
              +\int_0^B(\omega(b)k_b-k_0)\frac{\dd r}{r}\right]\dd z.
 \label{eq:gf_Eterms}
\end{align}
Integrating $k_0$ along the fiber gives $k_0(\ell-\log|z|)$, and $a=r_0/r$ gives
$\int_{r_0}^B d(r_0/r)\dd r/r=c_\varphi-\int_0^{r_0/B}d(a)\dd a/a$.
Here $E_1,E_4$ correct for extending the $r,a$ integrals to zero,
$E_2$ captures kernel variation, $E_3$ the prior interaction and $E_5$ the tail $|z|>N$.

\emph{Kernel derivatives.} With $\eta_b\coloneqq zs_b(x)-\mu x$ we have
$k_b(z;g+us_\bullet(x))=k_b(z;g)\exp\{u\eta_b-u^2x^2/2\}$.
Thus $D_x^jk_b=k_b\mathsf P_j$ with
$(\mathsf P_0,\mathsf P_1,\mathsf P_2,\mathsf P_3)\coloneqq(1,\eta_b,\eta_b^2-x^2,\eta_b^3-3x^2\eta_b)$.
Completing the square isolates the dependence on $B$ through
$\Delta(g)\coloneqq \sup_{|b|\le B}\Delta_b(g)$, with
\[
 k_b=e^{\Delta_b(g)}\ph\bigl(\sqrt{S(b)}\,z-g(b)/\sqrt{S(b)}\bigr),
 \qquad \Delta_b(g)\coloneqq \tfrac12\{g(b)^2/S(b)-\mu^2\}.
\]
For $j\le3$ and $1\le q<\infty$, the score envelopes and
$\partial_b k_b=k_b\{zg'(b)-z^2S'(b)/2\}$ give
\begin{equation}\label{eq:gf_kernelbounds}
 \|D_x^jk_b\|_{L^q_x}+\|\partial_b D_x^jk_b\|_{L^q_x}
 \le P(K,|z|)e^{\Delta(g)}\exp\{-c(|z|-CK)_+^2\}.
\end{equation}
Here $P$ is a polynomial and $c,C>0$ since $\inf S>0$ and $|g(b)|\le K$. Integrating in $b$
bounds derivatives of $k_b-k_0$ and $\omega(b)k_b-k_0$ by this envelope times $C|b|$.

\emph{Remainder bounds.} Integrating in $r$ for $E_1,E_2,E_3$ and in $a$ for $E_4$ leaves factors
$r_0$, $r_0\log(B/r_0)$, $r_0\log(B/r_0)$ and $r_0/B$, respectively.
Local integrability of $\log|z|$ bounds the $z$ integral by a polynomial in $K$
times $n^{-1/2}(1+\ell)e^{\Delta(g)}$. Since $N=B\sqrt n$ dominates $K$ on $\mathcal B_n$,
$E_5$ is exponentially small there. Thus for $g=G_n$ on $\mathcal B_n$,
\begin{align}
 \|D_x^j\varepsilon_n(g)\|_{L^q_x}
 &\le C_{B,q}n^{-1/2}(1+\ell)(1+K)^m e^{\Delta(g)}+C_{B,q}e^{-c_B n},\label{eq:gf_epsbound}\\
 \|D_x^j\Gamma_B(g)\|_{L^q_x}
 &\le C_q B(1+K)^m e^{\Delta(g)},\qquad j\le3.\label{eq:gf_gammabound}
\end{align}
Here $m$ depends on $j,q$. Gaussian integration gives polynomial bounds on the derivatives of $h$.

\begin{auxlemma}[Exponential bound for the normalized kernel]\label{lem:constants}
Assume $\delta_B<1/2$ as in Theorem~\ref{thm:fisher}. Then for some $p>2$,
\[
 \limsup_{n\to\infty}\E[\mathbf1_{\mathcal B_n}e^{p\Delta(G_n)}]+\E e^{p\Delta(G)}<\infty.
\]
In case (i) use the $C^1$ norm and the field bounds in Appendix~\ref{app:generalproduct}.
\end{auxlemma}
\begin{proof}
In case (ii), $\delta_B^2=1-B^2/(e^{B^2}-1)<1/4$ since $B<1/2$.
Choose $2<p<p'$ with $p'\delta_B<1$. Fix $b$ and write
$u=c_b/\sqrt{S(b)}$, $v=\|R_b\|_2/\sqrt{S(b)}$. If $v=0$, $\Delta_b=0$ almost surely.
Otherwise $s_b/\sqrt{S(b)}=u s_0+v e_b$, where $e_b=R_b/\|R_b\|_2$.
In the normalized sums for the orthonormal pair $s_0,e_b$,
$2\Delta_b(G_n)$ has matrix $(u,v)^\top(u,v)-\operatorname{diag}(1,0)$
of trace zero and determinant $-v^2$, hence eigenvalues $\pm v$. Thus $2\Delta_b(G_n)\le vU_{n,b}^2$, where $U_{n,b}$
is the sum along the positive eigendirection divided by $\sqrt n$.
Its summands before scaling are centered with unit variance and finite third absolute moment. By Berry--Esseen, for $t\ge0$,
\[
 \Pr(\Delta_b(G_n)>t)\le2e^{-t/v}+C_b/\sqrt n.
\]
On $\mathcal B_n$, $\Delta_b\le C\log\ell$. Integrating the bound against
$p'e^{p't}\dd t$ up to this cutoff yields
$\E[\mathbf1_{\mathcal B_n}e^{p'\Delta_b(G_n)}]\le C_b+O_b(\ell^{C p'}/\sqrt n)$
since $p'v<1$. For $G$ the projected variable is standard normal.

On a fixed grid of mesh $h_{\rm grid}$, differentiation and $\inf S>0$ give
$\Delta\le\max_i\Delta_{b_i}+Ch_{\rm grid}K^2$. For sufficiently small $h_{\rm grid}$, the exponential bounds
on $K^2$ and H\"older's inequality with exponents $p'/p$ and $p'/(p'-p)$ prove the claim.
\end{proof}

\begin{auxlemma}[Localized field means]\label{lem:fieldmean}
With $p$ from Lemma~\ref{lem:constants}, take $J_0=9$, $2/p<\tau<1$ and
$\mathcal A_n\coloneqq \mathcal B_n\cap\{\Delta(G_n)\le\tau\log\ell\}$.
Then $\Pr(\mathcal A_n^c)=O(\ell^{-\xi})$ for some $\xi>2$.
If continuous $F_n\to F$ uniformly on compact field sets and
$|F_n(G_n)|\le C(1+K_n)^m e^{\Delta(G_n)}$ on $\mathcal A_n$ for fixed $m$,
then $\mathbf1_{\mathcal A_n}F_n(G_n)\Rightarrow F(G)$ with convergence
of means. This includes $\E_xD_x^2\Gamma_B$ and, in case (ii),
$\mathcal H_B\coloneqq \E_xD_x^3\Gamma_B$.
\end{auxlemma}
\begin{proof}
Markov's inequality gives $\Pr(\mathcal A_n^c)\le \Pr(\mathcal B_n^c)+O(\ell^{-p\tau})$.
The field CLT and tightness give convergence in law. Lemma~\ref{lem:constants} and
H\"older's inequality give a localized $L^2$ bound. The kernel bounds give continuity
of the derivative integrals on bounded fields.

\end{proof}

\begin{auxlemma}[Logarithmic derivative reduction]\label{lem:logreduction}
In case (ii) of Theorem~\ref{thm:fisher}, put $U(g)\coloneqq -h(g(0))+c_{\varphi}+\Gamma_B(g)$ and
$\mathcal Z_n(g)\coloneqq \ell+U(g)+\varepsilon_n(g)$. For $j=2,3$, we have
\[
 \E_{D_n,x}\mathbf1_{\mathcal A_n}
 |\ell D_x^j\log \mathcal Z_n(G_n)-D_x^jU(G_n)|
 \leq C_B\{\ell^{-1}+n^{-1/2}(1+\ell)\}\longrightarrow0.
\]
Write $\mathcal U_{j,B}(g)\coloneqq \E_xD_x^jU(g)$. Thus
$\mathcal U_{2,B}=-h''(g(0))+\E_xD_x^2\Gamma_B(g)$ and
$\mathcal U_{3,B}=\mathcal H_B$. For the finite quadratic normalizer of Appendix~\ref{gf:transfer},
\begin{equation}\label{eq:gf_reduction}
 \E\left|\ell\{n^{j/2}\E_x[\widetilde\Psi^{(j)}(0)\mid D_n]
 -\mathbf1_{\{j=2\}}\}
 -\mathbf1_{\mathcal A_n}\mathcal U_{j,B}(G_n)\right|\longrightarrow0.
\end{equation}
The scaled conditional quantity converges in law to $\mathcal U_{j,B}(G)$ with convergence of means.
For $j=2$ the $C^1$ field CLT and bounds in Appendix~\ref{app:generalproduct} suffice.
\end{auxlemma}
\begin{proof}
\emph{Denominator.} Write $F=\mathcal Z_n(G_n)$ and $F_i=D_x^i\mathcal Z_n(G_n)$.
On $\mathcal A_n$, $(1+K)^m e^\Delta=O((1+\log\ell)^{m/2}\ell^\tau)=o(\ell)$,
so $F\ge\ell/2$ for large $n$. By \eqref{eq:gf_epsbound}--\eqref{eq:gf_gammabound}
and Lemma~\ref{lem:constants}, $F-\ell$ and $\|F_i\|_{L^3_x}$ for $1\le i\le3$ are
uniformly $o(\ell)$ there and bounded in localized $L^2(D_n)$.
In $D_x^j\log F$ the leading term satisfies
$\ell F_j/F-D_x^jU=D_x^j\varepsilon_n-F_j(F-\ell)/F$,
giving the claimed bound by Cauchy--Schwarz.
The other terms are $-F_1^2/F^2$ for $j=2$ and $-3F_1F_2/F^2+2F_1^3/F^3$ for $j=3$.
Each is $O(\ell^{-2})$ in absolute mean since $\|F_1\|_{L^3_x}/F=O(1)$.

\emph{Removing the cutoff.} The prefactor in \eqref{eq:partition} contributes $x^2$
at order two and zero at order three. Averaging uses $\E X^2=1$ and $\E X^3=0$.
By Appendix~\ref{gf:moments} and Jensen,
$\|n^{j/2}\E_x|\widetilde\Psi^{(j)}(0)|\|_{L^2(D_n)}=O(1)$.
The complement costs $O(\ell\Pr(\mathcal A_n^c)^{1/2})=o(1)$, proving \eqref{eq:gf_reduction}.
Apply Lemma~\ref{lem:fieldmean} for the limit. For bounded contrasts at order two
use the $C^1$ bounds and replace $x$ by $s_0(x)$, with $\E_qs_0^2=1$.
\end{proof}
Appendix~\ref{gf:transfer} transfers \eqref{eq:gf_reduction} to the exact likelihood,
uniformly in $\rho$ by integration of the next cumulant.

\subsection{Direct Normalization and the Training Functional Variance}\label{gf:normalization}
On bounded $C^3$ sets, dividing the moment integrals by $\ell$
gives $z\Rightarrow N(g(0),1)$ under the normalized quadratic law $P_n^g$, with convergence of all moments.
For fixed $\epsilon>0$ and $k\ge0$, $P_n^g(|b|>\epsilon)+\E_{P_n^g}(|z|^k b^2)=O_{B,\epsilon,k,K}(\ell^{-1})$
since both numerators are bounded and the normalizer grows like $\ell$.
The localized exponential bounds and Appendix~\ref{gf:moments} on $\mathcal A_n^c$
preserve the order in outer mean. Tightness (Appendix~\ref{gf:tails}) now gives
$\E_x\V_{P_n^{G_n}}(zs_b(x))\to1$ in probability.
By uniform integrability (Appendix~\ref{gf:moments}) and transfer (Appendix~\ref{gf:transfer}),
\begin{equation}\label{eq:gf_freshnormalization}
 n\E_x[V\mid D_n]\longrightarrow1\quad\text{in }L^1,
 \qquad n\E V\longrightarrow1.
\end{equation}
The same bounds give $\sup_\rho\E\E_{\pi_\rho}|f_x|^k=O(n^{-k/2})$ for fixed $k\ge2$.
For any polynomial $A(z,b)$, $\partial_\theta\E_{P_\theta} A
=\Cov_{P_\theta}(A,H_n-Q_n)=O_{L^1}(n^{-1/2})$ by \eqref{eq:gf_mixedtransfer} and
Appendix~\ref{gf:moments}, transferring its moments to the exact posterior.
The third moment bound and exchangeability give
$\E V_{n+1}^{\rm tr}=(n+1)\E\I(1)=(n+1)\E V+O(n^{-1/2})\to1$.

\emph{Fourth cumulant for the IJ correction.}
At $\rho=0$, put $A\coloneqq-\sqrt n f_x$ and $W\coloneqq xz$. By \eqref{eq:gf_mixedtransfer},
$\|s_b-s_0\|_2\le C|b|$ and $\E\E_{\pi_n}z^2b^2\to0$, $A-W\to0$ in joint $L^2$,
hence in $L^4$ by the sixth moment bound. Multilinearity, conditional Jensen and H\"older give
\[
 \E|\cum_{4,\pi_n}(A)-\cum_{4,\pi_n}(W)|
 \le C\|A-W\|_4(\|A\|_4+\|W\|_4)^3=o(1).
\]
The first four posterior moments of $z$ differ from those of $N(G_n(0),1)$ by $o_{\mathbb P}(1)$,
so $\cum_{4,\pi_n}(z)\to0$ in $L^1$ by the eighth moment bound.
At insertion weight zero, $x$ is independent of $\pi_n$, giving
$n^2\E|\Psi^{(4)}(0)|=3\E|\cum_{4,\pi_n}(z)|+o(1)=o(1)$.
The fifth moment bound above gives $\sup_s\E|\Psi^{(5)}(s)|=O(n^{-5/2})$.
Integration yields $\sup_s\E|\Psi^{(4)}(s)|=o(n^{-2})$.

\subsection{Asymptotic Expansion of the Squared Speed}\label{gf:invlog}
We derive the curves in Figure~\ref{fig:singular} under Theorem~\ref{thm:fisher}(ii) with a uniform prior.
Fix an integer $k\ge3$ with $(k+1)\delta_B<1$ (valid through $k=5$ at $B=0.2$).
Write $\dot F(g)\coloneqq\partial_t F(tg)|_{t=1}$. With $U,\mathcal Z_n$ from
Lemma~\ref{lem:logreduction}, we obtain the asymptotic expansion as $n\to\infty$
\[
 d_n\coloneqq1-n\E V=\sum_{j=1}^k\alpha_j\ell^{-j}+O(\ell^{-k-1}),\qquad
 \alpha_j\coloneqq(-1)^j\E[U(G)^{j-1}\dot U(G)].
\]
In the product model take $s_b(x)=x$, so $\Gamma_B=0$. Its training exponent is exact
and the fresh log likelihood ratio has the additional term $-z^2/(2n)$.
By \eqref{eq:fisher-total}, $\alpha_1$ is $1/2-J_1(B)$ in the mixture and $1/2$ in the product model.

\emph{Gaussian replacement.}
Set $F\coloneqq\log\mathcal Z_n$ and $A(g)\coloneqq\E_x D_x^2 F(g)$.
By \eqref{eq:gf_transfercumulants} and \eqref{eq:partition},
$d_n=-\E A(G_n)+O(n^{-1/2})$ since $\E x^2=1$.
For deterministic $g$, \eqref{eq:gf_polynomial} holds for $P_n^g$ with
$\Lambda=\|g\|_\infty$ and fixed curvature bounds $1\le S\le C$.
Derivatives of $\log Z_n$ in directions $u_i$ are joint cumulants of $zu_i(b)$.
Hence derivatives of $F$ through order five have norms bounded by polynomials in
$\|g\|_\infty$ uniformly in $n$. The same holds for $A$ through order three since
$\E_x\|s_\bullet(x)\|_\infty^2<\infty$.
Replace the summands of $G_n$ successively by independent copies of $G/\sqrt n$.
The mixed partial sums have bounded sup-norm moments of every fixed order by the
Rosenthal argument in Appendix~\ref{gf:moments}. The linear and quadratic Taylor terms
match conditionally by equality of means and covariance kernels. The expected remainder
per replacement is $O(n^{-3/2})$, giving $\E A(G_n)=\E A(G)+O(n^{-1/2})$.
For an independent copy $G'$ of $G$, differentiate
$\E F(G+tG')=\E F(\sqrt{1+t^2}\,G)$ twice at zero. Since $G'$ and $s_\bullet(x)$
have the same covariance, $\E A(G)=\E\dot F(G)$.

\emph{Expansion.}
At $G$ put $W_n\coloneqq U+\varepsilon_n$, $y\coloneqq W_n/\ell$ and $L\coloneqq\dot F(G)$.
By the proof of Lemma~\ref{lem:constants}, $\E e^{p\Delta}<\infty$ for some $p>k+1$.
Fix $k+1<r<p$.
The kernel estimates in Appendix~\ref{gf:fibers} extend to radial derivatives by
$\dot k_b=(zG(b)-\mu^2)k_b$. For $E_5$ use $\mathbf1_{\{|z|>N\}}\le |z|/N$
in \eqref{eq:gf_kernelbounds} after the $O(|b|)$ cancellation in $k_b-k_0$.
Thus $U,\dot U\in L^r$ and $\|\varepsilon_n\|_r+\|\dot\varepsilon_n\|_r=O((1+\ell)/\sqrt n)$
by H\"older's inequality and Gaussian tails of $K$. The finite geometric identity gives
\[
 L=\frac{\dot W_n}{\ell+W_n}
 =\frac{\dot W_n}{\ell}\sum_{j=0}^{k}(-y)^j+(-y)^{k+1}L.
\]
By H\"older and $\|L\|_{r/(r-k-1)}=O(1)$, the $j=k$ term and remainder are $O_{L^1}(\ell^{-k-1})$. Replacing $W_n,\dot W_n$ by $U,\dot U$
for $j<k$ and taking negative expectations gives the result. By exchangeability and
\eqref{eq:leading}, $1-\E V_n^{\rm tr}=d_{n-1}+O(n^{-1/2})$ has the same expansion
since $\ell_n-\ell_{n-1}=O(n^{-1})$.

\section{Proof of Theorem~\ref{thm:fisher} for Gaussian Components}\label{app:null}
We derive the common pole and volume correction, then isolate the within-fiber term.
We retain $\ell,\sigma,r_0$ from Appendix~\ref{app:gaussianfoundations}.

\subsection{Common Pole and Free Energy}\label{app:pole}
Since $\E_qs_b=0$, Taylor's formula factors $K(a,b)\coloneqq\KL(q\|p_{a,b})$ as
\[
 K(a,b)=(ab)^2 F(a,b),\qquad F(a,b)\coloneqq \int_0^1(1-r)\E_q\left[\frac{s_b(X)^2}{(1+rab s_b(X))^2}\right]\dd r.
\]
Before squaring, the denominator is $(1-ra)+ra e^{bX-b^2/2}\ge e^{-B|X|-B^2/2}$.
Integrable polynomial and exponential envelopes ensure
$F>0$, $F\in C^2$ up to the boundary and $F(a,0)=1/2$.
For the product model $F=1/2$.
On each branch $b=\sigma r$, decompose the amplitude
$\mathcal W_s(a,r)\coloneqq \varphi(a,\sigma r)F(a,\sigma r)^s$ into its value at zero,
its two axial increments and a mixed remainder $O(ar)$, locally
uniformly in complex $s$. In $\int K^s \varphi\,\dd a\dd b$ the constant terms contribute
\[
 \frac{2 B^{2s+1} \varphi_0(1/2)^s}{(2s+1)^2}.
\]
The $O(a)$ and $O(r)$ increments contribute at most a simple pole at $-1/2$ after integration in the other coordinate. The mixed term
is holomorphic for $\Re s>-1$. Thus the first pole at $-1/2$ is double,
without assuming $L^p(q)$ analyticity of the log density ratio.

\emph{Free energy.} By \eqref{eq:partition} and tightness in Appendix~\ref{gf:tails},
$Z_n(G_n)/(\varphi_0\sqrt{2\pi}e^{G_n(0)^2/2}\ell_n)\to1$ in probability.
By interpolation as in Appendix~\ref{gf:transfer},
$\log Z_{\rm exact}-\log Z_{\rm quad}
=\int_0^1\E_{P_\theta}(H_n-Q_n)\dd\theta=O_{L^1}(n^{-1/2})$.
Restoring $n^{-1/2}$ and the fixed prior normalization yields
$F_n=\tfrac12\log n-\log\log n+O_{\mathbb P}(1)$.
The product model has exact exponent $zG_n(0)-z^2/2$ and the same expansion.
Appendix~\ref{gf:normalization} gives both variance limits, with $s_b(x)=x$
and remainder $-z^2/(2n)$ for the product model.

\subsection{Transfer of Conditional Moments}\label{app:transfer}
By \eqref{eq:gf_mixedtransfer}, replacing $H_n,\sqrt n L_x$ by $Q_n,\sqrt n L_x^0$
costs $O(n^{-1/2})$ in every fixed $L^p$ along the interpolation, uniformly in $\rho$.
We show that this rate extends to the scaled conditional moments.

Under the posterior $P$, let $E_z$ denote expectation given $z$. The five terms $\V_P(E_z A)$, $\E_P\V_z A$, $\cum_{3,P}(E_z A)$, $\E_P\cum_{3,z}(A)$ and $\Cov_P(E_z A,\V_z A)$ are polynomials in moments and conditional moments of degree at most three in $A$.

\emph{Joint interpolation.} Set $R\coloneqq H_n-Q_n+\rho(L_x-L_x^0)$, $A_0\coloneqq \sqrt n L_x^0$ and $\Delta A\coloneqq \sqrt n(L_x-L_x^0)$.
From the quadratic law $P_0$ at weight $\rho$, interpolate via $P_\theta\propto e^{\theta R}P_0$ and $A_\theta\coloneqq A_0+\theta\Delta A$.
All tilts are positive, so the $z$ marginals share null sets and we can tilt
the same conditional laws on almost every fiber. Thus
\[
 \partial_\theta E_{z,\theta}A_\theta^j
 =\Cov_{z,\theta}(A_\theta^j,R)+jE_{z,\theta}(A_\theta^{j-1}\Delta A).
\]
For example, the variance of $m_A\coloneqq E_{z,\theta}A_\theta$ has derivative
$2\Cov_{P_\theta}(m_A,\partial_\theta m_A)+\Cov_{P_\theta}((m_A-\E_{P_\theta}m_A)^2,R)$.
The last covariance reflects the change in the marginal law of $z$.
Each derivative term contains at most three factors of $A_\theta$
and one $R$, or two of $A_\theta$ and one $\Delta A$. Conditional Jensen
and H\"older therefore bound the mean absolute derivative by
$C(\norm R_4+\norm{\Delta A}_4)$ when $\norm{A_\theta}_4$ is bounded.
For fixed data, compactness and boundedness justify differentiation for almost every $z$ under the marginal law.
We may thus average and integrate in $\theta$ with $A=\sqrt n L_x$. The claim follows from \eqref{eq:gf_mixedtransfer}, with $\ell n^{-1/2}\to0$.
For a change in weight from zero to $\rho$, the same bound holds with $R=\rho L_x$, $\Delta A=0$.

\subsection{Logarithmic Derivative of the Finite-Fiber Integral}\label{app:logderivative}
Lemma~\ref{lem:logreduction} with $j=2$ and Appendix~\ref{gf:transfer} separate the tangent and fiber terms,
\begin{equation}\label{eq:secondcoef}
\lim_{n\to\infty}\ell_n(n\E V_{\rm mix}-1)=-\E h''(\Xi)+\E_{G,x}D_x^2\Gamma_B(G),\qquad \Xi\sim N(0,1).
\end{equation}
We use the empirical exponential moment in Lemma~\ref{lem:constants} only on $\mathcal B_n$.

\emph{Tangent term.} Let $\widetilde Z\mid\Xi\sim N(\Xi,1)$, so $\Xi\mid\widetilde Z\sim N(\widetilde Z/2,1/2)$. Conditioning on $\widetilde Z$ yields
\[\E h''(\Xi)=\E[((\widetilde Z-\Xi)^2-1)\log|\widetilde Z|]=\tfrac12\E[(Y^2-1)\log|Y|]=\tfrac12,\quad Y\sim N(0,1).\]
The last equality follows by integration by parts since $y\ph(y)\log|y|\to0$ at zero and infinity.

\emph{Fiber term.} We give the calculation also for Appendix~\ref{app:generalproduct},
where $c_b$ need not equal one. For polynomial $F$ and $\mu=G(0)$,
\begin{equation}\label{eq:gaussid}
 \E_G[k_b(z;G)F(\mu)]=\ph_{0,2}(c_bz)\,\E_{U\sim N(c_bz/2,1/2)}F(U),
 \qquad \ph_{0,2}(y)=e^{-y^2/4}/(2\sqrt\pi).
\end{equation}
Averaging over $G(b)-c_b\mu$, independent of $\mu$ with variance $S(b)-c_b^2$,
leaves $\ph(c_bz-\mu)$. Completing the square gives \eqref{eq:gaussid}. Thus averaging
$D_x^2k_b=k_b\{(zs_b(x)-\mu s_0(x))^2-s_0(x)^2\}$ over $x,G$ yields
$\ph_{0,2}(c_bz)[z^2(S(b)-3c_b^2/4)-1/2]$.
On each half-line the zeroth and second moments of $\ph_{0,2}(c_bz)$ are
$1/(2c_b)$ and $1/c_b^3$, so the integral is $\|R_b\|_2^2/c_b^3$, zero at $b=0$.
The $O(|b|)$ cancellation in Appendix~\ref{gf:fibers} justifies Fubini, giving
$\E_{G,x}D_x^2\Gamma_B(G)=J_{\rm shape}$. Here $c_b=1$, so the result is
$J_\omega(B)$ for the mixture and zero for the product.

\emph{Multiplicity and fiber volume.}
For the uniform priors of Section~\ref{sec:fisher}, put $k\coloneqq m-1$.
Then $-\log(|t|/B)$ is a sum of $m$ independent unit exponentials.
This gamma law and the independent fair sign give the prior density
$\{\log(B/|t|)\}^k/(2Bk!)$ on $0<|t|<B$. The gamma Laplace transform at $2s$ yields
$\E_{\rm prior}(t^2/2)^s=(B^2/2)^s/(1+2s)^m$ for $\Re s>-1/2$.

For independent standard normals $\mu\coloneqq\sqrt n\,\bar X$ and $U$, completing the
square at $\rho=0$ gives $z=\mu+U$ at fixed $\mu$ with weight
$W\coloneqq(1-L/\ell)^k\mathbf1_{\{L<\ell\}}$, where $L\coloneqq\log|\mu+U|$ and $\ell=\ell_n$.
For every fixed $1\le p<\infty$, binomial expansion gives $W=1-kL/\ell+O_{L^p}(\ell^{-2})$
under the joint law since $L$ has all absolute moments and the Gaussian tail beyond
$e^\ell$ decays faster than any inverse power of $\ell$.

\emph{Expansion of the normalized expectation.} Let $\langle\cdot\rangle$ denote the normalized weighted expectation at fixed $\mu$.
Since $W$ is nonincreasing in $|z|$, its conditional covariance with $|z|^j$
is nonpositive for $j>0$. Thus $\langle|z|^j\rangle\le\E_U|\mu+U|^j$,
and $\langle |U|^j\rangle$ has all finite moments over $\mu$.
Put $D\coloneqq \E_U(W-1)$ and $R_A\coloneqq \E_U[A(W-1)]$ for $A=U,U^2-1$.
Since $\E_U A=0$, iterating $(1+D)\langle A\rangle=R_A$ gives
$\langle A\rangle=(1-D)R_A+D^2\langle A\rangle$.
By conditional Jensen and H\"older, $D,R_A=O_{L^p}(\ell^{-1})$ for every fixed finite $p$, so
\[
 \|DR_A\|_2+\|D^2\langle A\rangle\|_2
 \le \|D\|_4\|R_A\|_4+\|D\|_8^2\|\langle A\rangle\|_4=O(\ell^{-2}).
\]
Thus $\langle A\rangle=-k\E_U[AL]/\ell+O_{L^2}(\ell^{-2})$
without a pointwise lower bound on $1+D$. Since $\E[(U^2-1)L]=1/2$ by the tangent calculation,
\[
 \E\V_{\pi_0}(z)=1+\E\langle U^2-1\rangle-\E[\langle U\rangle^2]
 =1-\frac{k}{2\ell}+O(\ell^{-2}).
\]
The likelihood ratio integrated against the prior equals
$\sqrt{2\pi/n}\,e^{\mu^2/2}\ell^k(1+D)/(2Bk!)$.
Hence $F_n=\tfrac12\log n-k\log\log n+O_{\mathbb P}(1)$.

\emph{From variance to speed.} For $f_x=t^2/2-tx$ and independent standard normal $x$,
$n\E V=\E\V_{\pi_0}(z)+\E\V_{\pi_0}(z^2)/(4n)$, with the last term $O(n^{-1})$.
At weight $\rho$, the unweighted Gaussian has precision $1+\rho/n$
and mean $(\mu+\rho x/\sqrt n)/(1+\rho/n)$. The same radial moment bound
gives $\sup_\rho\E\E_{\pi_\rho}|f_x|^3=O(n^{-3/2})$ and hence
$\sup_\rho\E|\I'(\rho)|=O(n^{-3/2})$. The uniform expansion follows by integration,
as $n^{-1/2}=o(\ell^{-2})$. By exchangeability,
$\E V_n^{\rm tr}=n\E\I_{n-1,X_n}(1)=\tfrac n{n-1}\{1-k/(2\ell_{n-1})+O(\ell_{n-1}^{-2})\}$,
where $\ell_{n-1}=\ell_n+O(n^{-1})$.
For the cumulative action, sum using
$\sum_{n>B^{-2}}(n\ell_n^2)^{-1}<\infty$ and
$\sum_{B^{-2}<n<N}(2n\ell_n)^{-1}=\log\log N+O(1)$.

\subsection{Conditional Moments on Fibers of Logarithmic Volume}\label{app:mark}
Writing $zs_b(x)=zx+d_x$, we show that a single residual moment can contribute
at order $1/\ell$, while products of conditional residual moments are negligible.
\begin{lemma}[Residual moments on fibers]\label{lem:marked}
Fix $\beta_F>0$, a nonnegative polynomial $\mathfrak p$, and $1<p_0<\infty$. Under Theorem~\ref{thm:fisher}(ii), let $F(z,b,g,x)$ be measurable and continuous in $(z,b,g)$ for $q$-almost every $x$, with
\[
 |F(z,b,g,x)|\leq |b|^{\beta_F}\mathfrak p(1+\norm g_{C^3},|z|)h_F(x),
 \qquad h_F\geq0,\quad\E_q h_F^{p_0}<\infty.
\]
Then
\begin{equation}\label{eq:marked}
\ell_n\E_{D_n,x}\E_{P_n^{G_n}}F\longrightarrow
\E_{G,x}\int_{\R}\int_0^B\omega(\sigma r)k_{\sigma r}(z;G)F(z,\sigma r,G,x)\frac{\dd r}{r}\dd z.
\end{equation}
For the Gaussian observables $\mathsf A_x\coloneqq zs_b(x)$ and $d_x\coloneqq \mathsf A_x-zx$, fix $k\geq2$ and integers $j_i\geq1$. Let $\mathfrak q$ be a polynomial in $z,x,g(0)$ and finitely many moments $U_{rs}\coloneqq \E_{P_n^g}[z^r\mathsf A_x^s]$, $r,s\in\mathbb N_0$. With $g=G_n$, $P=P_n^{G_n}$ and $E_z$ conditional expectation given $z$,
\[
 \ell_n\E_{D_n,x}\E_P\left[|\mathfrak q|\prod_{i=1}^k|E_zd_x^{j_i}|\right]\longrightarrow0.
\]
All degrees and moment indices are fixed before $n\to\infty$.
\end{lemma}
\begin{proof}
\emph{Single moments.} Integrate $d_x^j$ on $[r_0,B]$ against
$\{\varphi(r_0/r,\sigma r)/\varphi_0\} k_{\sigma r}(z;g)\dd r/r$ to obtain $N_j(z)$.
Use $|d_x|^j$ for $N_j^{\rm abs}$ and set both integrals to zero for $r_0>B$.
The marginal density is $N_0/Z$, where $Z\coloneqq \int N_0\dd z=\mathcal Z_n(g)$ by \eqref{eq:partition}.
On bounded fields $Z/\ell\to1$ uniformly. In \eqref{eq:marked}, $r^{\beta_F}$ ensures integrability at zero. Gaussian domination in $z$ and $\E h_F<\infty$ ensure uniform convergence on compact $C^3$ sets and continuity of the limit. Completing the square bounds its absolute value, and the corresponding finite integral on $\mathcal A_n$, by
$C B^{\beta_F}(1+K)^m e^{\Delta(g)}\E h_F$, $K=1+\norm g_{C^3}$. Lemmas~\ref{lem:constants}--\ref{lem:fieldmean} supply the localized uniform integrability.

For fixed $g$, $S(b)\ge1$ and Appendix~\ref{gf:moments} imply $\E_{P_n^g}|z|^r\leq C_r(1+K)^{r+1}$. Hence on $\mathcal A_n^c$, independence of $x$ and Cauchy--Schwarz in the training data bound the scaled expectation by $C\ell\Pr(\mathcal A_n^c)^{1/2}=o(1)$. The field CLT and cutoff removal therefore prove \eqref{eq:marked}. 

\emph{Products.} At fixed $z\ne0$ on bounded fields, $N_0\sim\ell k_0(z;g)$ and $N_j^{\rm abs}=O(1)$ for $j\ge1$, since $|d_x|\le |zb|h(x)$ with all moments of $h$ finite. Each $E_zd_x^j=N_j/N_0$ is then $O(\ell^{-1})$, so the scaled product below is $O(\ell^{1-k})$.
For $j=\sum_i j_i$, conditional H\"older on $\mathcal A_n$ gives
\[
 \ell\,\frac{N_0(z)}Z\prod_i |E_zd_x^{j_i}|
 \le \frac{\ell}Z N_j^{\rm abs}(z)\le 2N_j^{\rm abs}(z),
\]
with zero assigned where $N_0=0$. Each $U_{rs}$ is bounded by a polynomial in $K$ times a function of $x$ with all moments. Hence multiplication by $|\mathfrak q|$ preserves integrability. Compact convergence, localized uniform integrability and the bound on the complement prove the claim.
\end{proof}
\emph{Within-fiber variance.} We apply Lemma~\ref{lem:marked} to prove \eqref{eq:fisher-T} and \eqref{eq:fisher-Tstar} for $T=T_*$.
At fixed $z$, $zx+d_x$ has the same variance as $d_x$. Apply the lemma to $d_x^2$ and subtract the negligible term $\ell\E(E_z d_x)^2$. Since $\E_x d_x^2=z^2(S(b)-1)$ and the field-averaged second moment on each half-line is 1 by \eqref{eq:gaussid}, the coefficient is \eqref{eq:Jw}. Transfer by Appendix~\ref{app:transfer} and use \eqref{eq:feat-split} for the marginal limit.

In both models, by Appendix~\ref{gf:normalization}, $\E\E_{\pi_n}z^2\to\E[1+G(0)^2]=2$ and $\E\E_{\pi_n}z^2b^2\to0$. Since $|F(a,b)-1/2|\le C|b|$, Cauchy--Schwarz implies $n\E G_g=\E\E_{\pi_n}[z^2F(a,b)]\to1$. By \eqref{eq:kl-int}, $n\E\Sigma\to1/2$, so $\E_x\Sigma=G_g-B_g$ implies $n\E B_g\to1/2$.
This proves Theorem~\ref{thm:fisher}(ii).

\section{Proof of Theorem~\ref{thm:cubic} on the Third Cumulant}\label{app:third}
We evaluate the three terms in \eqref{eq:feat-cum3} for $L_x=-f_x$ using the Gaussian moments
\[
K_{21}(b)\coloneqq \E[Xs_b(X)^2]=\frac{2(e^{b^2}-1)}b,\qquad
K_{30}(b)\coloneqq \E s_b(X)^3=\frac{e^{3b^2}-3e^{b^2}+2}{b^3}.
\]
Centering $L_x$ gives the path score. By Appendix~\ref{app:transfer}, we may replace $\sqrt n L_x$ by $\mathsf A_x=zx+d_x$
with conditional mean $m_x=zx+E_zd_x$. Each term carries a factor $n^{-3/2}$.

\emph{Within fibers ($S_\perp$).}
By Lemma~\ref{lem:marked}, the terms $-3(E_z d_x)(E_z d_x^2)+2(E_z d_x)^3$ in the conditional third cumulant are negligible after averaging. Expanding $R_b(X)^3=(s_b(X)-X)^3$ and using $\E X^2s_b(X)=b$ and $\E X^3=0$ gives
\[z^3\E(s_b(X)-X)^3=z^3\{K_{30}(b)-3K_{21}(b)+3b\}.\]
The bracket is odd in $b$. By \eqref{eq:gaussid}, the unnormalized field-averaged third moments on the positive and negative half-lines are $4/\sqrt\pi$ and $-4/\sqrt\pi$. Thus $b=\sigma r$ yields $P_\omega(B)$ in \eqref{eq:cubic-P}.

\emph{Coupling ($S_\times$).}
Expanding the covariance gives
\[\Cov(m_x,\V_z \mathsf A_x)=\E_{P_n^g}\big[(zx+E_zd_x-\E_{P_n^g}\mathsf A_x)\{E_zd_x^2-(E_zd_x)^2\}\big].\]
By Lemma~\ref{lem:marked}, products of two conditional residual moments are negligible.
By Appendix~\ref{gf:normalization}, $\E_{P_n^g}\mathsf A_x\to\mu x$ in every fixed $L^p_x$
uniformly on compact field sets. For the resulting $n$-dependent products,
H\"older's inequality and the localized moment bounds of Lemma~\ref{lem:marked}
ensure uniform integrability, so we can remove the field cutoff.
Expanding $XR_b(X)^2$ and averaging over $x$ leaves
\[z^2(z-\mu)\E[X(s_b(X)-X)^2]=z^2(z-\mu)\{K_{21}(b)-2b\}.\]
By \eqref{eq:gaussid}, $\mu$ has weighted mean $z/2$. Combining the odd bracket with both half-line moments and the factor of three gives $Q_\omega(B)$ in \eqref{eq:cubic-Q}.

\emph{Marginal ($S_\parallel$).}
Under $P=P_n^g$ put $\delta_x\coloneqq E_zd_x$, $\bar\delta_x\coloneqq\E_P\delta_x$ and $u\coloneqq z-\E_P z$.
Then $m_x-\E_P m_x=xu+\delta_x-\bar\delta_x$. Averaging over $x$ eliminates $x^3\E_P u^3$. For the quadratic and cubic terms,
\begin{align*}
 \E_P[|u|(\delta_x-\bar\delta_x)^2]&\le 2\E_P[(1+u^2)\delta_x^2]+2\E_P[1+u^2]\,\E_P\delta_x^2,\\
 \E_P|\delta_x-\bar\delta_x|^3&\le 8\E_P|\delta_x|^3\le 8\E_P[|\delta_x|\,E_z d_x^2].
\end{align*}
Here $\bar\delta_x^2\le\E_P\delta_x^2$. By Lemma~\ref{lem:marked}, both bounds are $o(\ell^{-1})$ in mean, even with $|x|$ in the quadratic term.
Only $3x^2\E_P[(u^2-\E_Pu^2)\delta_x]$ remains. Convergence on bounded fields and localized uniform integrability justify replacing $\E_P z,\E_P u^2$ by $\mu,1$.
Now $\E_x[x^2d_x]=zb$ and \eqref{eq:gaussid} replaces $(z-\mu)^2-1$ by $z^2/4-1/2$.
On $z>0$, $z(z^2/4-1/2)\ph_{0,2}(z)$ integrates to $1/(2\sqrt\pi)$. Combining both branches with $b=\sigma r$ yields \eqref{eq:cubic-M}.

\emph{Sum and signs.}
The three integrands sum to $8K_{30}(r)-12K_{21}(r)+3r$ when we express $M_\omega+P_\omega+Q_\omega$ using the measure
$\bar\omega(r)\,\dd r/(r\sqrt\pi)$ in \eqref{eq:cubic-R1}. The small-$B$ orders follow from $\bar\omega(r)=1+O(r^2)$, $K_{30}(r)=3r+4r^3+O(r^5)$ and $K_{21}(r)=2r+r^3+O(r^5)$. For $r>0$, $K_{21}(r)-2r>0$. In
$K_{30}(r)-3K_{21}(r)+3r$ the linear term vanishes and the coefficient
of $r^{2j-3}$ is $(3^j-3-6j)/j!>0$ for $j\ge3$.
Since the prior is positive near the crossing, all three contributions are positive.
Interpolation gives uniformity in $\rho$, proving Theorem~\ref{thm:cubic} for the mixture.
Appendix~\ref{app:nullresponse} treats the product model.

\subsection{Conditional Limit and the Gaussian Product Model}\label{app:nullresponse}
Define
$R_{\mathrm{FD},n}^{\mathrm{cond}}=2\E_x[\Sigma\mid D_n]/\E_x[V\mid D_n]$.
For fixed $B$ and $\mathcal H_B(G)$ as in Lemma~\ref{lem:fieldmean},
\begin{equation}\label{eq:cubic-cond}
\frac{\sqrt n\,\ell_n}{B}(R_{\mathrm{FD},n}^{\mathrm{cond}}-1)
\Rightarrow\frac{\mathcal H_B(G)}{3B}.
\end{equation}
By \eqref{eq:gf_reduction}, Appendix~\ref{gf:transfer} and Lemma~\ref{lem:fieldmean},
$n^{3/2}\ell_n\E_x[\I'(0)\mid D_n]\Rightarrow\mathcal H_B(G)$ with convergence of means. Since $\sup_\rho\E|\Psi^{(4)}(\rho)|=O(n^{-2})$, integrating against $(1-\rho)^2$ gives the limit $\mathcal H_B(G)/3$ for the scaled numerator $n^{3/2}\ell_n\E_x[2\Sigma-V\mid D_n]$, again with convergence of means. By \eqref{eq:gf_freshnormalization}, $n\E_x[V\mid D_n]\to1$ in $L^1$, proving \eqref{eq:cubic-cond} by Slutsky's theorem. Since $\E\mathcal H_B(G)=M_\omega+P_\omega+Q_\omega$, the ratio of expectations in \eqref{eq:R1} yields \eqref{eq:cubic-R1}. Slutsky's theorem alone does not justify taking expectations in \eqref{eq:cubic-cond}.

\emph{Nondegeneracy.} For every admissible $B$, the $C^3$ support of $G$
contains all $g_t(b)=tb$ since $\Xi_2$ has full support and the independent
centered Gaussian remainder in Appendix~\ref{gf:tails} has zero in its support. Along this line $\E_xD_x^3 k_b=k_b(z^3K_{30}(b)-3zb)$
and $\partial_t k_b=zbk_b$. Integrating over both half-lines yields
\[
\left.\frac{\dd}{\dd t}\mathcal H_B(g_t)\right|_{t=0}
=3\int_0^B\bar\omega(r)\frac{K_{30}(r)-rS(r)}{S(r)^{5/2}}\,\dd r>0
\]
since $K_{30}(r)-rS(r)=rS(r)\{S(r)(e^{r^2}+2)-1\}>0$ for $r>0$
by $S(r)\ge1$, and $\bar\omega(0)=1$.
Appendix~\ref{gf:fibers} justifies differentiation and ensures continuity. Thus the limit is nondegenerate.

\emph{Subsequent small-$B$ limit.} At $b=0$ the $x$ average of $D_x^3k_b$ vanishes by symmetry.
Since $\partial_bs_b(x)|_0=(x^2-1)/2$, differentiating the kernel polynomial of
Appendix~\ref{gf:fibers} gives
$\partial_b\E_xD_x^3 k_b|_0=3zk_0\{(z-\mu)^2-1\}$.
Two $b$ derivatives of $\omega(b)D_x^3k_b$ preserve the integrable envelope
\eqref{eq:gf_kernelbounds} up to polynomial factors. Thus Taylor's remainder integrates to
$O_{L^1}(B^2)$ against $\dd r/r$. With $b=\sigma r$, integration by parts gives
$\mathcal H_B(G)=3B\int |z|\ph''(z-\mu)\dd z+O_{L^1}(B^2)
=6B\ph(\mu)+O_{L^1}(B^2)$.
Hence the limit in \eqref{eq:cubic-cond} approaches $2\ph(\Xi_1)$ with mean $1/\sqrt\pi$.

\emph{Gaussian product model.}
Write $\mu=\sqrt n\,\bar X$. Under $\pi_\rho$, $z=\sqrt n\,ab$ has density proportional to
\[
 e^{z(\mu+\rho x/\sqrt n)-(1+\rho/n)z^2/2}
 \int_{|z|/\sqrt n}^B \varphi\left(\frac{|z|}{\sqrt n r},\operatorname{sgn}(z)r\right)\frac{\dd r}{r},
 \qquad 0<|z|<B\sqrt n .
\]
For fixed $z\ne0$ the integral is $\varphi_0(\ell_n-\log|z|)+O(1)$ since
$\varphi(a,b)-\varphi_0=O(a+|b|)$. For $\ell_n\ge1$, this integral divided by $\ell_n$ is at most
$C(1+|\log|z||)$ since $\varphi$ is bounded. Gaussian domination gives convergence of all posterior moments
to those of $N(\mu,1)$ for fixed $(\mu,x)$, uniformly in $\rho$. Since \eqref{eq:gf_sandwich} holds globally
with $\Lambda=|\mu|+|x|$, $W=2$ and $c=1/2$, \eqref{eq:gf_polynomial} permits averaging over independent
standard normals $\mu,x$.

At $\rho=0$, symmetry of $x$ and $f_x=t^2/2-tx$ give
\[
 n^2\E\I'_{\rm prod}(0)
 =-\frac{\E\cum_{3,\pi_n}(z^2)}{8n}
 -\frac32\E\cum_{\pi_n}(z,z,z^2)\longrightarrow-3,
\]
since $\cum(Z,Z,Z^2)=2$ for $Z\sim N(\mu,1)$.
Also $n^2\Psi^{(4)}(\rho)=\cum_{4,\pi_\rho}(xz-z^2/(2\sqrt n))$
converges to zero in $L^1$ uniformly in $\rho$ by the same moment argument.
By integration, $n^2\E\I'_{\rm prod}(\rho)\to-3$ uniformly. Since
$n\E V_{\rm prod}\to1$, \eqref{eq:R1} implies $n(R_{\mathrm{FD},\rm prod}-1)\to-1$.

\section{Proof of Theorem~\ref{thm:fisher} for Bounded~Component~Contrasts}
\label{app:generalproduct}
We show why the amplitude term disappears at fixed $T_*$, using Section~\ref{sec:class}(i) and Appendix~\ref{app:gaussianfoundations}.

\emph{Localization and transfer.}
Use $G_n,S_n$ from Appendix~\ref{app:gaussianfoundations} and $K_n\coloneqq 1+\norm{G_n}_{C^1}$.
Bounded derivatives, Hoeffding's bound and $\sup|f|\le|f(0)|+\int|f'|$ give
$\|K_n\|_p+\sqrt n\|\sup_b|S_n-S|\|_p\le C\sqrt p$ for $p\ge2$,
so $\sup_n\E e^{dK_n^2}<\infty$ for some $d>0$.
The CLT in $H^2\hookrightarrow C^1$ gives $G_n\Rightarrow G$ with covariance $\E_q s_b s_{b'}$
\citep{ledoux1991}. The limit inherits this bound.

Set $c_*\coloneqq \inf_b(bc_b)'>0$. Integrating from zero gives $c_b\ge c_*$, hence $S(b)\ge c_*^2$.
Since $S_n$ is uniformly Lipschitz in $b$ with a deterministic constant, Hoeffding's inequality on a fine enough fixed grid gives
$\inf_b S_n(b)\ge c_*^2/2$ except with probability $O(e^{-cn})$.
Since $|ts_b|\le B\sup |s_b|<1$, we have $y-Cy^2\le\log(1+y)\le y-cy^2$ at $y=ts_b$.
On this event every interpolated exponent therefore satisfies \eqref{eq:gf_sandwich}
with $\Lambda=C+K_n$ and fixed $W$. The normalization argument in Appendix~\ref{gf:moments}
gives \eqref{eq:gf_polynomial}. On the complement use $|z|\le B\sqrt n$.

Throughout the finite domain,
\[
 |H_n-Q_n|\leq\tfrac12z^2\sup_b|S_n-S|+C|z|^3n^{-1/2},\qquad
 |\sqrt n\log(1+ts_b(x))-zs_b(x)|\leq Cz^2n^{-1/2}.
\]
H\"older's inequality gives \eqref{eq:gf_mixedtransfer}. For $T$ or $T_*$, Appendix~\ref{app:transfer}
lets us use the finite quadratic law at $\rho=0$ for the scaled functionals
with mean absolute error $O(n^{-1/2})$, uniformly in $\rho$.

\emph{Finite-fiber expansion.}
Use \eqref{eq:kernel}--\eqref{eq:partition} with this $S$ and covariance.
Completing the square in Appendix~\ref{gf:fibers} requires only $\inf S>0$ and
bounded $S,S'$. With $x$ replaced by $s_0(x)$ in the tangent terms,
\eqref{eq:gf_kernelbounds} holds for $j\le2$ with $K=1+\norm g_{C^1}$.
The five errors in \eqref{eq:gf_Eterms} thus satisfy \eqref{eq:gf_epsbound},
and integration gives \eqref{eq:gf_gammabound} through order two.
Lemmas~\ref{lem:constants}--\ref{lem:logreduction} therefore apply at order two.
As in Appendix~\ref{app:pole}, $\mathcal Z_n(G_n)/\ell\to1$ in probability,
and integrating $\E_{P_\theta}(H_n-Q_n)$ changes the log normalizer by $O_{L^1}(n^{-1/2})$,
giving the same free-energy expansion.
Since $\E_qs_0^2=1$, the tangent calculation and \eqref{eq:gaussid} in Appendix~\ref{app:logderivative}
give $\ell(n\E V-1)\to-1/2+J_{\rm shape}$, with $J_{\rm shape}=0$ for the product.

\emph{Fixing $T=ab$.} Now $d_x=z(s_b(x)-s_0(x))=O(|z|\,|b|)$ uniformly in $x$.
Lemma~\ref{lem:marked} applies with $C^1$ since $S\ge c_*^2$ suffices for its Gaussian envelope.
In particular, for fixed $z\ne0$ on bounded fields, $\ell N_1^2/(ZN_0)=O(\ell^{-1})$
and on $\mathcal A_n$ this ratio is bounded by $2N_2$.
Thus only the second moment contributes. By \eqref{eq:gaussid} its half-line coefficient is
$\|s_b-s_0\|_2^2/c_b^3=(\|R_b\|_2^2+(c_b-1)^2)/c_b^3$.
Integrating and subtracting from the total gives \eqref{eq:fisher-T}.

\emph{Fixing $T_*$.} The tangent part of $zs_b(x)$ depends only on $y=c_bz=\sqrt nT_*$.
Write $\sigma=\operatorname{sgn}y$. We have $\partial_r(rc_{\sigma r})\ge c_*$. The minimum fiber radius solves $r_{\min}c_{\sigma r_{\min}}=|y|/\sqrt n$ and is asymptotic to $|y|/\sqrt n$ for fixed $y\ne0$. The exact domain and Jacobian are
\[
 0<|y|\leq\sqrt n Bc_{\sigma B},\qquad r_{\min}(y)\leq r\leq B,
 \qquad \dd z\frac{\dd r}{r}=\frac1{c_b}\dd y\frac{\dd r}{r}.
\]
The transformed kernel is $k_b(y/c_b;g)/c_b$, with prior factor
$\varphi(|y|/(\sqrt nrc_b),b)/\varphi_0$ and residual $d_x^*=yR_b(x)/c_b=O(|y|\,|b|)$.
Since $c_b\ge c_*$, completing the square after rescaling yields
the same integrated envelope $C(1+K)^m e^{\Delta(g)}$.
The joint normalizer $Z$ is unchanged. For fixed $y\ne0$ and bounded fields, the prior
factor differs from one by $O(r+|y|/(\sqrt n\,r))$. The error has bounded integral against
$\dd r/r$ from $r_{\min}$ to $B$. The kernel differs from $k_0(y;g)$ by $O_{y,K}(r)$.
Thus the transformed moments satisfy $N_0^*=\ell k_0(y;g)+O_{y,K}(1)$ and
$N_1^*=O_{y,K}(1)$. For fixed $y\ne0$, $\ell(N_1^*)^2/(ZN_0^*)\to0$ uniformly on bounded fields. On $\mathcal A_n$ the ratio is at most $2N_2^*$, bounded by $C_K y^2e^{-cy^2}$ for $\|g\|_{C^1}\le K$. Its integral satisfies the envelope above. Lemma~\ref{lem:fieldmean} and the complement estimate in Lemma~\ref{lem:marked} thus give convergence in mean. The kernel averages to $\ph_{0,2}(y)/c_b$. Integration against the mean squared residual $y^2\norm{R_b}_2^2/c_b^2$ on the half-line gives $\norm{R_b}_2^2/c_b^3$, proving \eqref{eq:fisher-Tstar} uniformly in $\rho$ by Appendix~\ref{app:transfer}.

\emph{Leading SLT invariants.}
In both models, $K=(ab)^2F$ with $F>0$, $F\in C^2$ and $F(a,0)=1/2$ as in Appendix~\ref{app:pole}, giving the double pole.
The argument of Appendix~\ref{gf:normalization} on bounded $C^1$ sets gives convergence
of the $z$ moments to those of $N(g(0),1)$ and $\E_{P_n^g}z^2b^2=O(\ell^{-1})$.
Thus $\E\E_{\pi_n}z^2\to2$ and $\E\E_{\pi_n}z^2b^2\to0$ by the CLT, transfer and uniform integrability.
Appendix~\ref{app:mark} then gives $n\E G_g\to1$ and $n\E B_g\to1/2$.
Exchangeability gives $\E V_{n+1}^{\rm tr}=(n+1)\E\I(1)\to1$.
The mixed moment bounds give $\sup_\rho\E|\I'|+\E V^{3/2}=O(n^{-3/2})$, completing the proof.

\FloatBarrier
\section{Coarse-Grained Updates}\label{app:projection}
\emph{Proof of Proposition~\ref{prop:projection}.}
Every $Q\in\mathcal Q_T(\pi_n)$ preserves the conditional law $\pi_n^t$ for $Q^T$-almost every $t$.
By the chain rule,
$\KL(\pi_\rho\|Q)=\E_{\pi_\rho^T}\KL(\pi_\rho^t\|\pi_n^t)+\KL(\pi_\rho^T\|Q^T)$.
Only the last term varies. It vanishes precisely when $Q^T=\pi_\rho^T$.
Taking $Q=\pi_n$ yields \eqref{eq:conditional-projection}.

\emph{Conditional tilt.}
Assume $|f|\le A$, where $f=f_x$. Set $a_t(\rho)\coloneqq\log\E_{\pi_n}[e^{-\rho f}\mid T=t]$.
Since $a_t''(s)=\V_{\pi_s^t}f$, the conditional loss is
\[
 k_t(\rho)\coloneqq \KL(\pi_\rho^t\|\pi_n^t)=\rho a_t'-a_t
 =\int_0^\rho s a_t''(s)\dd s=\rho^2v_f/2-\rho^3\kappa_f/3+r_t.
\]
Each conditional tilt has density ratio at most $e^{2A}$. Under any law,
$|\cum_4(f)|\le19\E f^4$ by $\E|f-\E f|^4\le16\E f^4$ and $\V(f)^2\le\E f^4$.
Taylor's formula therefore gives
$|r_t|\le(19/8)\rho^4e^{2A}\E_{\pi_n}[f^4\mid T=t]$.

\emph{Change of marginal.}
In $K_T(\rho)=\int_0^\rho s\,\E_{t\sim\pi_\rho^T}\V_{\pi_s^t}f\,\dd s$, the outer expectation uses the marginal at $\rho$ throughout. For any $\pi_n$-integrable $g(T)$,
$\partial_s\E_{\pi_s}g=-\Cov_{\pi_s}(g,f)$ and
$\partial_s^2\E_{\pi_s}g=\cum_{\pi_s}(g,f,f)$.
Since $\Cov_{\pi_n}(v_f,f)=\Cov_{\pi_n}(v_f,m_f)$, the first derivative gives
the covariance term in \eqref{eq:projection}. Thus
$K_T(\rho)-\int_0^\rho s\I_\perp(s)\dd s=-\rho^3\Cov_{\pi_n}(m_f,v_f)/6+O(\rho^4)$.

To bound the remainder, let $M_4\coloneqq \E_{\pi_n}f^4$. By Jensen's inequality,
$v_f\le\E_{\pi_n}[f^2\mid T]$ and $|\kappa_f|\le8\E_{\pi_n}[|f|^3\mid T]$.
H\"older's inequality bounds the four terms of $\cum_{\pi_s}(v_f,f,f)$
by $e^{2A}M_4$, $e^{4A}M_4$, $2e^{4A}M_4$ and $2e^{6A}M_4$, and
$|\Cov_{\pi_s}(\kappa_f,f)|$ by $16e^{4A}M_4$. Hence the errors in the linear
expansion of $\E_{\pi_\rho}v_f$ and the constant approximation to
$\E_{\pi_\rho}\kappa_f$ are at most $3\rho^2 e^{6A}M_4$ and $16\rho e^{4A}M_4$,
respectively. Combining these bounds with $\E_{\pi_\rho^T}|r_T|\le(19/8)\rho^4e^{4A}M_4$
gives $3/2+16/3+19/8<10$. 

\emph{Proof of Corollary~\ref{cor:projection}.}
At $\rho=1$, we bound the fourth moment in \eqref{eq:projection}.
In case (ii), the mixture density ratio lies between $1$ and $e^{bX-b^2/2}$, so
$|f_X|\le A\coloneqq B|X|+B^2/2$. Integrating \eqref{eq:gf_envelope} yields
$|f_X|\le |z|h_0(X)/\sqrt n$. By independence and \eqref{eq:gf_moments},
$\E[e^{6A}\E_{\pi_n}f_X^4]\le n^{-2}\E\E_{\pi_n}z^4\,\E_{\ph}[e^{6A}h_0^4]=O(n^{-2})$.
In case (i), $B\sup|s_b|<1$ gives $|f_X|\le C\min(1,|z|/\sqrt n)$,
so Appendix~\ref{app:generalproduct} yields the same bound.
Thus the expected absolute remainder is $O(n^{-2})$. By H\"older's inequality,
the cubic term is $O_{L^1}(n^{-3/2})$.
Theorem~\ref{thm:fisher} gives the leading term. In (ii), applying Theorem~\ref{thm:cubic}
to the cubic coefficient $\{2S_\perp(0)+S_\times(0)\}/6$ proves \eqref{eq:projection-cubic}.
In the product model $f_X$ depends only on $ab$, so $K_T\equiv0$.

\FloatBarrier
\section{Proof and Consequences of Proposition~\ref{prop:local-separation}}
\label{app:local}
We prove \eqref{eq:local-separation} and the rate, then study testing and prediction.
\begin{proof}
\emph{Local coordinates.}
Set $d\coloneqq b/\delta$, $v\coloneqq\sqrt n\,(ab-m_0\delta)$ and $\eta\coloneqq m_0(d-m_0)/\sqrt2$.
Thus $ad=m_0+\delta v$, so $v$ and $T$ determine each other.
For $\xi_i\coloneqq X_i-m_0\delta$, put $Z_j\coloneqq n^{-1/2}\sum_i H_j(\xi_i)$,
using orthonormal Hermite polynomials for $\ph$ with $H_1(y)=y$, $H_2(y)=(y^2-1)/\sqrt2$.
The centered law mixes unit-variance normals with means $-m_0\delta$ and $(b_0-m_0)\delta$.
Thus $\E Z_1=0$, $\E Z_2=\eta_0$ and $(Z_1,Z_2)\Rightarrow N((0,\eta_0),I_2)$
by the triangular-array CLT. For $1\le j\le5$, independence and
$\E_{\xi\sim N(h,1)}H_j(\xi)=h^j/\sqrt{j!}$ bound all fixed moments of $Z_j$ uniformly.

\emph{Likelihood expansion.}
Write $r(y)\coloneqq p_{a,b}(y+m_0\delta)/\ph(y)-1$ and
$u_j\coloneqq\{(1-a)(-m_0)^j+a(d-m_0)^j\}/\sqrt{j!}$.
Envelopes of the form $W(y)=C(1+|y|)^k e^{C|y|}$ bound $(1+r)^{-1}$ and have moments
of all orders under the centered true law and $\ph$. Expanding in the shifts gives, uniformly,
\[
 r(y)=\delta^2\{v y+u_2H_2(y)\}+\sum_{j=3}^5\delta^j u_jH_j(y)
       +O(\delta^6 W(y)),\qquad
 u_2=\eta+\delta v(d-2m_0)/\sqrt2 .
\]
Thus $\sqrt{n/2}\,a(1-a)b^2=u_2-\delta^2v^2/\sqrt2$ equals $\eta$ at $v=0$ and is $\eta+O(\delta)$ for bounded $v$.

Write $\mathbb P_n$ for the empirical law of the $\xi_i$ and $W_n$ for a generic bound
of order $O_{L^p}(1)$ for each fixed $1\le p<\infty$.
Since $n\delta^4=1$ and $u_j$ is bounded for $j\ge2$,
$\sum_i r(\xi_i)=vZ_1+u_2Z_2+\delta u_3Z_3+O(\delta^2 W_n)$.
The empirical Gram matrix of $H_1,H_2,H_3$ is $I_3+O_{L^p}(\delta^2)$
since centering cancels the linear shift and sampling fluctuations are $O_{L^p}(n^{-1/2})$.
Thus $\sum_i r(\xi_i)^2=v^2+u_2^2+O(\delta^2(1+v^2)W_n)$.
The absolute cubic remainders in the log expansion sum to at most $C\delta^2(1+|v|^3)\mathbb P_n W$. Hence
\[
 A_n\coloneqq\sum_i\log(1+r(\xi_i))
 =vZ_1+u_2 Z_2-\tfrac12(v^2+u_2^2)+\delta u_3Z_3+O(\delta^2(1+|v|^3)W_n).
\]

\emph{Posterior tails.}
By a binomial tail bound, except with probability $O(e^{-c_1 n})$,
a fixed positive fraction of the $\xi_i$ satisfy $1\le|\xi_i|\le2$.
Here $r(\xi_i)=\delta^2(v\xi_i+O(1))=O(\delta)$ even for $|v|=O(\delta^{-1})$,
and the sum of squares on this subset is at least $c_2v^2-C$.
Use $\log(1+r)\le r-c_3r^2$ there and $\log(1+r)\le r$ elsewhere.
Absorbing $vZ_1$ into the quadratic term gives $A_n\le K_n-c_4v^2$,
where $K_n\coloneqq C(1+Z_1^2+\sum_{j=2}^5|Z_j|+\mathbb P_n W)$ has uniformly
bounded moments of all fixed orders. For $|v|\le1$, $|\log(1+r)-r|\le\delta^4 W$,
so $A_n\ge-K_n$ after enlarging $C$.

The Jacobian $\delta^2/|d|$ gives a prior density proportional to
$\varphi((m_0+\delta v)/d,\delta d)/|d|$.
For $|v|\le1$ and large $n$, the middle third of $(m_0,B_0)$ is admissible for $d$ and has length bounded away from zero. Thus the normalizer is at least $C^{-1}e^{-K_n}$.
For $|v|>C\sqrt{K_n}$, the Gaussian tail absorbs $e^{2K_n}$,
bounding the posterior density of $v$ by $C e^{-c_5v^2}w_n(v)$.
Here $w_n(v)\coloneqq[\log(B_0/|m_0+\delta v|)]_+$ is the integral of $1/|d|$ over the allowed branch.
For $|v|\le m_0/(2\delta)$, $w_n\le\log(2B_0/m_0)$.
Otherwise $|v|^k e^{-c_5v^2}\le C_k e^{-c_6/\delta^2}$. Since
$\int w_n(v)\dd v=2B_0/\delta$, this tail, including the negative branch,
contributes $O(\delta^{-1}e^{-c_6/\delta^2})$. Using $|v|\le (B_0+m_0)/\delta$ on the exceptional event,
we obtain $\sup_n\E\E_{\pi_n}|v|^k<\infty$ for every fixed $k\ge1$.

\emph{A fixed interval for each fiber.}
To compare the posteriors, choose $0<c<\min(m_0,B_0-m_0)$ uniformly on the stated compact set.
On $|\delta v|\le c$, put $w\coloneqq m_0+\delta v$ and parametrize each fiber by
$d=w+(B_0-w)t$, $0\le t\le1$. The prior weight in $(v,t)$ is $(B_0-w)\varphi(w/d,\delta d)/d$.
At $w=m_0$ set $h\coloneqq u_2=\eta_+t$, $\dot u_2\coloneqq\partial_wu_2$, $g\coloneqq u_3$ and
$j\coloneqq\partial_w\log\{(B_0-w)\varphi(w/d,0)/d\}$, differentiating at fixed $t$.
On the true mean fiber, $h=\eta$.
Elsewhere in the window, $u_2=h+\delta v\dot u_2+O(\delta^2v^2)$.
Evaluating the weight at $w=m_0,\delta=0$ yields the prior factor in $P_{Z_2}$
since $\mathrm{d}d/d=\mathrm{d}h/(h+d_0)$ there.
On this window in $(v,h)$, the log density ratio $D$ of the posterior to $Q_n\coloneqq N(Z_1,1)\otimes P_{Z_2}$
is $O(\delta(1+|v|^3)W_n)$ up to normalization.
Under the additional prior condition, $\log\varphi(w/d,\delta d)=\log\varphi(w/d,0)+O(\delta^2)$, so
\[
 D=\delta(vA+gZ_3)+O(\delta^2(1+|v|^3)W_n),\qquad A\coloneqq j+\dot u_2(Z_2-h).
\]

On this window we interpolate by $\Pi_s\propto e^{sD}Q_n$, $0\le s\le1$.
After increasing $K_n$, both unnormalized log densities and their convex combinations satisfy
the quadratic upper and local lower bounds above.
The tail argument bounds $\E_{\Pi_s}|v|^k$ in every $L^p$ uniformly in $s$.
For either untruncated endpoint law $P$ and $W_0\coloneqq\{|\delta v|\le c\}$, conditioning gives
$|\E_P[f\mid W_0]-\E_P f|\le\E_P[|f|\mathbf1_{W_0^c}]+P(W_0^c)\sup_{W_0}|f|$.
For $|f|\le1+|v|^k$, higher moments and Markov's inequality bound this by
$O_{L^p}(\delta^r)$ for every $r>0$.
We bound $\partial_s\E_{\Pi_s}f=\Cov_{\Pi_s}(f,D)$ in absolute value and integrate to obtain
$\|\sup_{|f|\le1+|v|^k}|\E_{\Pi_1}f-\E_{\Pi_0}f|\|_p=O(\delta)$.
Since $|\eta-h|\le C\delta|v|$ there,
$F(\pi_n)\coloneqq\E_{\pi_n}\V_{\pi_n}(\eta\mid v)=\V_{P_{Z_2}}(h)+O_{L^1}(\delta)$.
Indeed, $F$ is the infimum of $\E_{\pi_n}(\eta-f(v))^2$ over $|f|\le\sup|\eta|$,
and the bounds are uniform over these losses.

\emph{Response and training variance.}
For fresh and training data,
$\sqrt n\log(1+r(y))=vy+\eta H_2(y)+O(\delta(1+v^2)W(y))$.
By H\"older and the moment bounds, the posterior mean square of the remainder is
$O_{L^1}(\delta^2)$ for a fresh draw or on average over the training points.
At fixed $v$, $v\xi$ is constant for each fresh $\xi=x-m_0\delta$. Thus
$n\I_{\perp,T}(0)=H_2(\xi)^2 M'(Z_2)+O_{L^1}(\delta)$ by the bound on $F(\pi_n)$
and independence of $\xi$ and $D_n$. Since $\E H_2(\xi)^2\to1$,
$n\E_x[\I_{\perp,T}(0)\mid D_n]=M'(Z_2)+o_{L^1}(1)$, which averages to $\Phi$.
For $C_n\coloneqq\Cov_{\pi_n}((v,\eta)^\top)$ and the leading $2\times2$ Gram block $\widehat G_n$,
$V_n^{\rm tr}=\operatorname{tr}(C_n\widehat G_n)+o_{L^1}(1)$.
Replacing $\widehat G_n$ by $I_2$ incurs an $o_{L^1}(1)$ error by Cauchy--Schwarz and the
fourth moment bound. For fresh data use $\E\widehat G_n$. The product limit gives
$\E\operatorname{tr}C_n\to1+\Phi$. Subtraction gives the marginal limit.

\emph{Prediction.}
The centered true and predictive densities are $(1+r_0)\ph$ and $(1+\bar r)\ph$,
where $\bar r\coloneqq\E_{\pi_n}r$.
The expansion and moment bounds yield $\|r_0\|_p+\|\bar r\|_p=O(\delta^2)$
jointly over the data and $\ph$ for fixed $p$. Since $\int(r_0-\bar r)\ph=0$ and $W$ bounds both inverse ratios,
Taylor expansion and H\"older's inequality yield $\E B_g=\tfrac12\E\int(r_0-\bar r)^2\ph+O(\delta^6)$.
The Hermite terms from $H_3$ onward have $L^2$ norm $O(\delta^3)$ and are orthogonal to $H_1,H_2$. Hence
\[
 2Y_n=\E\big[(\E_{\pi_n}v)^2+(\E_{\pi_n}u_2-\eta_0)^2\big]+O(\delta^2)
 \longrightarrow 2Y_\infty .
\]
By continuity, convergence in \eqref{eq:local-separation} along every convergent sequence on the compact set implies uniformity.

\emph{Prediction rate under the additional prior condition.}
The first-order terms cancel in expectation.
Differentiating again yields $\partial_s^2\E_{\Pi_s}f=\Cov_{\Pi_s}(f,(D-\E_{\Pi_s}D)^2)$,
which is $O_{L^p}(\delta^2)$ for polynomially bounded $f$ by H\"older's inequality.
Expand at $s=0$ and use independence under $Q_n$. With brackets and covariances
under $P_{Z_2}$, we obtain
\[
\begin{aligned}
 \E_{\pi_n}v &= Z_1+\delta\langle A\rangle+O_{L^p}(\delta^2),\\
 \E_{\pi_n}u_2 &= M(Z_2)+\delta\{Z_1(\langle\dot u_2\rangle+\Cov(h,A))
                 +Z_3\Cov(h,g)\}+O_{L^p}(\delta^2).
\end{aligned}
\]
In both squared terms of $2Y_n$, the leading and first-order coefficients have polynomially
bounded derivatives through order three in $(Z_1,Z_2,Z_3)$ since $h$ is bounded.
Successively replacing independent summands by Gaussians with matching means
and covariances changes each expectation by $O(n^{-1/2})$. The Taylor terms through
order two cancel, leaving $O(n^{-3/2})$ per summand by the uniform moment bounds
for unscaled summands and normalized partial sums.
The score vector has mean $(0,\eta_0,O(\delta))$ and covariance $I_3+O(\delta^2)$.
Coupling via the covariance square root adds $O(\delta^2)$ and yields independent
unit-variance Gaussians with these means. The leading terms then give $2Y_\infty$.
Both first-order coefficients are linear in $Z_1,Z_3$ given $Z_2$, so their expectations
are $O(\delta)$. Thus $Y_n-Y_\infty=O(\delta^2)$ and, separately,
$\E(\E_{\pi_n}v)^2=1+O(\delta^2)$.
\end{proof}

\subsection*{Consequences for the limiting experiment}
\emph{Proof of Corollary~\ref{cor:power}.}
Under $h_n$ the centered data are standard normal, yielding $P_Z$ with $Z\sim N(0,1)$.
At $(v,\eta)=(0,\eta_0)$ the expansion gives
$\log(\dd q_n^{\otimes n}/\dd h_n^{\otimes n})=\eta_0 Z_2-\eta_0^2/2+o_{\mathbb P}(1)$
under either law, with $Z_2$ asymptotically $N(0,1)$ under $h_n$ and $N(\eta_0,1)$ under $q_n$.
Since $\eta_0>0$, the null quantile converges, giving the stated likelihood ratio power.
Neyman--Pearson at size $\alpha+\epsilon$, followed by $\epsilon\downarrow0$, gives the bound.
Centering at $\bar X$ subtracts only $Z_1^2/\sqrt{2n}=o_{\mathbb P}(1)$ from $Z_2$, proving attainment.

\emph{Mean adjustment in \eqref{eq:tilt}.}
For $K(t)\coloneqq\log\E_p e^{t(X-m_0\delta)}$, $K''$ equals one plus the variance of the
tilted component means, so it lies in $[1,1+B_n^2]$.
The minimizer matches the mean. Since $\sqrt n K'(0)=\E_{\pi_n}v$, integrating
the curvature bounds twice and minimizing the resulting quadratics yields
$(\E_{\pi_n}v)^2/(2+2B_n^2)\le -n\min K=n\KL(p^\dagger\|p)\le(\E_{\pi_n}v)^2/2$.
Since $B_n^2=O(\delta^2)$, the limit and rate follow from those for $\E(\E_{\pi_n}v)^2$.
Subtraction from $Y_n$ gives the result for the remaining error.

\emph{Expansions in $b_0$.}
For a uniform prior with $a_0=1/2$ and $B_0=2b_0$, put $L\coloneqq\eta_0=d_0=b_0^2/(4\sqrt2)$.
Under $P_Z$, $U\coloneqq\eta/L$ has density proportional to
$e^{LGU+L^2(U-U^2/2)}/(1+U)$ on $[0,3]$.

At $L=0$ its mean is $\mu\coloneqq3/\log4-1\ne1$ and its variance is $V_U$.
Averaged products of conditional moments are even in $L$ by symmetry of $G$.
Bounded $U$ gives polynomial derivative bounds in $|G|$, permitting differentiation under the integral.
Hence $\Phi=L^2 V_U+O(L^4)$ and $2Y_\infty-1=L^2(\mu-1)^2+O(L^4)$ as $L\downarrow0$.

For large $b_0$ and $|G|\le L/2$, $u\coloneqq\eta-Z$ has the standard normal density
reweighted by $(1+u/A)^{-1}$ on $[-L-G,2L-G]$, with $A\coloneqq2L+G$.
Since $A+u\ge L$, the cubic expansion of the weight has remainder $O(u^4/L^4)$.
The Gaussian truncation error is exponentially small. The first and second moments are $-A^{-1}+O(L^{-3})$
and $1+2A^{-2}+O(L^{-4})$. By symmetry, $\E[A^{-2}\mathbf1_{\{|G|\le L/2\}}]=1/(4L^2)+O(L^{-4})$.
Averaging the variance on this event and using
$\V_{P_Z}(\eta)\le9L^2$ elsewhere gives
\[
\Phi=1+1/(4L^2)+O(L^{-4})=1+8/b_0^4+O(b_0^{-8}).
\]

\setlength{\bibsep}{2pt plus 1pt minus 1pt}

\end{document}